\documentclass[11pt]{article} 
\usepackage[letterpaper,margin=1in]{geometry}

\usepackage[T1]{fontenc}
\usepackage{xcolor}
\usepackage{microtype}
\usepackage{xspace}
\usepackage{verbatim}

\def\colorful{1}
\ifnum\colorful=1

\else

\fi

\newif\ifred
\redtrue

\usepackage{titlesec}
\titleformat*{\paragraph}{\bfseries}

\usepackage{amsthm}
\usepackage{amsmath,amssymb,amsfonts,mathtools}
\usepackage{empheq}
\usepackage{dsfont}
\usepackage{mathrsfs}
\usepackage{bbm}

\usepackage{graphicx}
\usepackage{enumitem}
\usepackage{caption}
\usepackage{framed}

\usepackage{tikz}
\usetikzlibrary{patterns}
\usetikzlibrary{arrows,shapes,automata,backgrounds,petri,positioning}
\usetikzlibrary{shadows}
\usetikzlibrary{calc}
\usetikzlibrary{spy}
\usetikzlibrary{angles,quotes}
\usetikzlibrary{matrix}

\usepackage{pgf,pgfplots}
\usepackage{pgfmath,pgffor}
\pgfplotsset{compat=1.17}

\usepackage{algorithm}
\usepackage[noend]{algpseudocode}

\definecolor[named]{ACMBlue}{cmyk}{1,0.1,0,0.1}
\definecolor[named]{ACMYellow}{cmyk}{0,0.16,1,0}
\definecolor[named]{ACMOrange}{cmyk}{0,0.42,1,0.01}
\definecolor[named]{ACMRed}{cmyk}{0,0.90,0.86,0}
\definecolor[named]{ACMLightBlue}{cmyk}{0.49,0.01,0,0}
\definecolor[named]{ACMGreen}{cmyk}{0.20,0,1,0.19}
\definecolor[named]{ACMPurple}{cmyk}{0.55,1,0,0.15}
\definecolor[named]{ACMDarkBlue}{cmyk}{1,0.58,0,0.21}

\usepackage{aliascnt}

\newtheorem{theorem}{Theorem}[section]

\newaliascnt{question}{theorem}

\aliascntresetthe{question}

\newaliascnt{cond}{theorem}

\aliascntresetthe{cond}

\newaliascnt{condition}{theorem}

\aliascntresetthe{condition}

\newaliascnt{lemma}{theorem}
\newtheorem{lemma}[lemma]{Lemma}
\aliascntresetthe{lemma}

\newaliascnt{corollary}{theorem}
\newtheorem{corollary}[corollary]{Corollary}
\aliascntresetthe{corollary}

\newaliascnt{corrollary}{theorem}

\aliascntresetthe{corrollary}

\newaliascnt{informal theorem}{theorem}
\newtheorem{informal theorem}[informal theorem]{Theorem (informal statement)}
\aliascntresetthe{informal theorem}

\newaliascnt{proposition}{theorem}
\newtheorem{proposition}[proposition]{Proposition}
\aliascntresetthe{proposition}

\newaliascnt{claim}{theorem}
\newtheorem{claim}[claim]{Claim}
\aliascntresetthe{claim}

\newaliascnt{fact}{theorem}
\newtheorem{fact}[fact]{Fact}
\aliascntresetthe{fact}

\newaliascnt{obs}{theorem}

\aliascntresetthe{obs}

\newaliascnt{observation}{theorem}

\aliascntresetthe{observation}

\newaliascnt{remark}{theorem}

\aliascntresetthe{remark}

\newaliascnt{infproposition}{theorem}

\aliascntresetthe{infproposition}

\newaliascnt{assumption}{theorem}

\aliascntresetthe{assumption}

\newaliascnt{definition}{theorem}
\newtheorem{definition}[definition]{Definition}
\aliascntresetthe{definition}

\usepackage[colorlinks,citecolor=blue,linkcolor=magenta,bookmarks=true]{hyperref}
\usepackage[nameinlink,capitalise]{cleveref}

\crefname{theorem}{Theorem}{Theorems}
\crefname{question}{Question}{Questions}
\crefname{conj}{Conjecture}{Conjectures}
\crefname{cond}{Condition}{Conditions}
\crefname{condition}{Condition}{Conditions}
\crefname{lemma}{Lemma}{Lemmas}
\crefname{corollary}{Corollary}{Corollaries}
\crefname{corrollary}{Corollary}{Corollaries}
\crefname{informal theorem}{Theorem}{Theorems}
\crefname{proposition}{Proposition}{Propositions}
\crefname{claim}{Claim}{Claims}
\crefname{fact}{Fact}{Facts}
\crefname{obs}{Observation}{Observations}
\crefname{observation}{Observation}{Observations}
\crefname{remark}{Remark}{Remarks}
\crefname{infproposition}{Proposition}{Propositions}
\crefname{assumption}{Assumption}{Assumptions}
\crefname{definition}{Definition}{Definitions}
\crefname{example}{Example}{Examples}

\crefname{algocf}{Algorithm}{Algorithms}
\Crefname{algocf}{Algorithm}{Algorithms}
\crefname{algorithm}{Algorithm}{Algorithms}
\Crefname{algorithm}{Algorithm}{Algorithms}

\crefname{ineq}{Inequality}{Inequalities}
\creflabelformat{ineq}{#2{\upshape(#1)}#3}

\crefname{section}{Section}{Sections}
\Crefname{section}{Section}{Sections}

\crefname{subsection}{Section}{Sections}
\Crefname{subsection}{Section}{Sections}

\crefname{subsubsection}{Section}{Sections}
\Crefname{subsubsection}{Section}{Sections}

\crefname{appendix}{Appendix}{Appendices}
\Crefname{appendix}{Appendix}{Appendices}

\creflabelformat{section}{#2#1#3}
\creflabelformat{subsection}{#2#1#3}
\creflabelformat{subsubsection}{#2#1#3}
\creflabelformat{appendix}{#2#1#3}

\crefname{sdp}{SDP}{SDPs}
\creflabelformat{sdp}{#2{\upshape(#1)}#3}

\crefname{lp}{LP}{LPs}
\creflabelformat{lp}{#2{\upshape(#1)}#3}



\DeclarePairedDelimiter\ceil{\lceil}{\rceil}

\newcommand{\eqdef}{\coloneqq}

\newcommand{\lp}{\left}
\newcommand{\rp}{\right}
\newcommand\norm[1]{\left\| #1 \right\|}

\renewcommand\vec[1]{\mathbf{#1}}
\DeclareMathOperator*{\pr}{\mathbf{Pr}}
\DeclareMathOperator*{\E}{\mathbf{E}}

\newcommand{\tr}{\mathrm{tr}}
\newcommand{\bx}{\mathbf{x}}

\newcommand{\bv}{\mathbf{v}}
\newcommand{\bu}{\mathbf{u}}
\newcommand{\bz}{\mathbf{z}}
\newcommand{\bw}{\mathbf{w}}
\newcommand{\btheta}{{\boldsymbol{\theta}}}
\newcommand{\bchi}{{\boldsymbol{\chi}}}

\newcommand{\bp}{\mathbf{p}}

\newcommand{\bI}{\mathbf{I}}

\newcommand{\bA}{\mathbf{A}}

\newcommand{\bC}{\mathbf{C}}
\newcommand{\bP}{\mathbf{P}}
\newcommand{\bGamma}{{\boldsymbol{\Gamma}}}

\renewcommand{\v}{\vec v}

\newcommand{\err}{\mathrm{err}}

\renewcommand{\H}{\mathcal H }
\newcommand{\X}{\mathcal X }

\newcommand{\R}{\mathbb{R}}

\newcommand{\eps}{\epsilon}

\newcommand{\poly}{\mathrm{poly}}

\newcommand{\polylog}{\mathrm{polylog}}

\newcommand{\sgn}{\mathrm{sign}}
\newcommand{\sign}{\mathrm{sign}}

\newcommand{\Ind}{\mathds{1}}

\newcommand{\ba}{\mathbf{a}}

\newcommand{\op}{\mathrm{op}}

\newcommand{\x}{\vec x}
\newcommand{\w}{\vec w}
\renewcommand{\u}{\vec u}

\newcommand{\opt}{\mathrm{opt}}

\newcommand{\iid}{{i.i.d.}\ }
\newcommand{\abs}[1]{\lp| #1 \rp|}

\renewcommand\Pr{\pr}

\begin{document}

\title{Near-Optimal Robust Learning of Halfspaces over the Hypercube}

\author{
Ilias Diakonikolas\thanks{Supported by ONR Award N00014-25-1-2268, 
NSF Award CCF-2611926, 
and a Guggenheim Fellowship.}\\
University of Wisconsin-Madison\\
\texttt{ilias@cs.wisc.edu}
\and
Giannis Iakovidis\thanks{Supported by ONR Award N00014-25-1-2268.}
\\
University of Wisconsin-Madison\\
\texttt{iakovidis@wisc.edu}
\and
Mingchen Ma\thanks{Supported by ONR Award N00014-25-1-2268.}\\
University of Wisconsin-Madison\\
\texttt{mingchen@cs.wisc.edu}
}

\maketitle

\begin{abstract}
We study the problem of learning halfspaces under the uniform
distribution on the Boolean hypercube $\{\pm1\}^d$ in the
presence of adversarial noise.
In the agnostic model, we give a $\poly(d,1/\eps)$ time
algorithm with misclassification error
$\widetilde{O}(\opt)+\eps$, where $\opt$ is the minimum error
achievable by any halfspace.
In the stronger nasty noise model, where an adversary can
arbitrarily corrupt an $\eta$-fraction of the examples,
including both the points and their labels,
we give a $\poly(d,1/\eta)$ time algorithm
that learns the target halfspace to error $\widetilde{O}(\eta)$.
The best previously known error guarantees achievable in
fully polynomial time were 
$O(\opt^c)+\eps$ and $O(\eta^c)+\eps$, respectively,
for $c\approx 1/25$~\cite{CKSV26}.
In both models, our algorithms achieve the information-theoretically
optimal dependence on the noise rate, up to logarithmic factors.

Our main technical contribution is a new algorithm for learning
halfspaces with adversarial label noise that succeeds under
a broader family of distributions on the hypercube. 
This generality allows us to handle nasty noise using
standard filtering techniques from robust statistics. 
Our algorithm proceeds in a sequence of rounds. In each round, we minimize
the hinge loss over the unclassified examples and use the
resulting halfspace to classify a subset of the remaining
domain. The main challenge is to choose this subset so that each
round makes sufficient progress and contributes little
to the overall error. We show how to do so using the spectrum of the second-moment
matrix of the examples misclassified by the current halfspace.
\end{abstract}

\setcounter{page}{0}

\thispagestyle{empty}

\newpage

\section{Introduction}

A halfspace, or linear threshold function (LTF), is a Boolean-valued
function $h: \R^d \to \{\pm 1\}$ of the form
$h(\bx) = \sgn(\bw \cdot \bx - t)$, where $\bw \in \R^d$
is the weight vector and $t \in \R$ is the threshold.
Learning halfspaces is a fundamental problem in machine learning,
with a history going back to the Perceptron algorithm
of~\cite{Rosenblatt:58}.
In this work, we study the efficient learnability of halfspaces
in the agnostic model~\cite{Haussler:92, KSS:94}, where the labels are arbitrary and the goal
is to achieve classification error competitive with that of the
best-fitting halfspace.

While halfspaces can be learned from a number of samples polynomial
in the dimension and inverse accuracy, the computational complexity
of learning them depends crucially on the learning model.
In the realizable PAC model~\cite{Valiant:84}, where the labels are
consistent with an unknown halfspace, learning is possible in
polynomial time via linear programming, without any assumptions
on the distribution of examples~\cite{MT:94}.
In contrast, in the agnostic model, even weak learning is
computationally hard in the distribution-free setting under
standard complexity assumptions~\cite{Daniely16,Tiegel22, DKR23}.
This computational intractability has motivated a substantial line
of work on distribution-specific agnostic learning, where one
makes assumptions on the marginal distribution of the examples
while allowing arbitrary labels; see, e.g.,~\cite{KKMS:08,ABL17,DKS18a}.

For concreteness, we define the agnostic learning problem,
allowing a relaxed error guarantee.

\begin{definition}[Semi-Agnostic Learning of Halfspaces] \label{def:agnostic}
    Let $\H$ be the class of halfspaces over $\R^d$, and let
    $F:[0,1]\to[0,1]$ be a nondecreasing function.
     For a distribution $D$ over $\R^d\times\{\pm1\}$,
     we use $D_{\x}$ to denote its marginal on $\R^d$.
    For a hypothesis $h:\R^d\to\{\pm1\}$, we define its error by
    $\err_D(h):=\Pr_{(\x,y)\sim D}[h(\x)\neq y],$
    and write $\opt_D:=\inf_{h\in\H}\err_D(h)$ for the optimal error within $\H$.
    Given an accuracy parameter $\eps\in(0,1)$, a confidence
    parameter $\delta\in(0,1)$, and \iid sample access to $D$,
    the goal of the learner is to output a hypothesis
    $\widehat h:\R^d\to\{\pm1\}$ such that, with probability
    at least $1-\delta$,
    $
        \err_D(\widehat h)\le F(\opt_D)+\eps.
    $
\end{definition}

When there is no confusion, we will also use $\opt$ for $\opt_D$.

The main general-purpose technique for distribution-specific agnostic
learning with error $\opt+\epsilon$ is the $L_1$-polynomial regression
method of~\cite{KKMS:08}.
Its sample and computational complexity is
$d^{O(k)}\poly(1/\epsilon)$, where $k$ is the minimum degree such that
every function in the target class admits a polynomial approximation with $L_1$-error
at most $\epsilon$ under the marginal distribution $D_{\x}$.
For most natural distributions of interest, the required degree grows with $1/\epsilon$, 
so this approach does not yield fully polynomial-time algorithms. 
For optimal error of $\opt+\epsilon$, 
known computational lower bounds give evidence that this limitation is inherent,
even under the Gaussian distribution and the uniform distribution
on the hypercube.
More specifically, fully-polynomial time learners are ruled out 
in the statistical query (SQ) model~\cite{DFTWW15,DKPZ21}, 
and for general algorithms via reductions from conjecturally hard average-case problems~\cite{KKMS:08,DKR23}.

Our focus is on obtaining error guarantees of the form
$F(\opt)+\epsilon$, with $F$ as small as possible, using algorithms
that run in time $\poly(d,1/\epsilon)$.
Substantial progress toward this goal has been made under
well-behaved continuous distributions, including Gaussian and,
more generally, logconcave marginals~\cite{ABL17, DKS18a,DKTZ20c,DKTZ22b,diakonikolas2024active,diakonikolas2026robust, DIKM26}.

In this work, we focus on the uniform distribution $U_d$ over the
Boolean hypercube $\{\pm1\}^d$.
Our understanding of robust learning under this prototypical discrete
distribution remains substantially more limited than in the
continuous setting. Specifically, the structured continuous distributions
studied in the literature exhibit anti-concentration for linear projections---a property
that known algorithmic approaches crucially exploit. 
For example, localization algorithms for isotropic
logconcave distributions use the fact that sufficiently
narrow slabs have small probability~\cite{ABL17}.
Such  anti-concentration is of course
lacking in the discrete setting, where a
hyperplane can contain a constant fraction of the total probability mass.
As a result, one needs different algorithmic ideas to handle the discrete setting. 

Earlier work on the Chow parameters problem~\cite{OS11:chow,DeDFS14} 
(see also~\cite{DK19-chow}) gave learners with dimension-independent error guarantees and
polynomial dependence on $d$, but with super-polynomial dependence
on $1/\epsilon$ and weak quantitative dependence on $\opt$.
More recently,~\cite{CKSV26} gave the first fully-polynomial time
algorithm for agnostically learning halfspaces under the uniform
distribution on the hypercube, achieving error 
$O(\opt^c)+\epsilon$ for a universal constant
$c\in(0,1)$.\footnote{In the agnostic setting considered here,
the guarantee of~\cite{CKSV26} has $c=1/25$.} 
While this result substantially improved the state-of-the-art,
its error guarantee remained far from linear in $\opt$.
This motivates the following question:
\begin{center}
{\em Can we develop fully polynomial-time algorithms for (semi)-agnostically
learning halfspaces under the uniform distribution on the Boolean
hypercube with near-optimal error $\widetilde{O}(\opt)+\epsilon$?}
\end{center}
We answer this question in the affirmative.
In fact, our polynomial-time algorithm for adversarial
label noise works under a broader class of distributions
on the hypercube satisfying certain regularity conditions.
This generality allows us to use standard filtering
techniques from robust statistics to extend our algorithm
to the stronger nasty noise model~\cite{BEK:02}, in which
the adversary can corrupt both the points and their labels.

\subsection{Our Results} \label{ssec:results}

We state our main result in the nasty noise model of~\cite{BEK:02} (see also~\cite{DKKLMS16, diakonikolas2023algorithmic}),
which we define below in our context.

\begin{definition}[Nasty Noise Model] \label{def:nasty}
    Let $f:\{\pm1\}^d\to\{\pm1\}$ be an unknown target halfspace,
    and let $D$ be the distribution of $(\x,f(\x))$ for $\x\sim U_d$.
    For a corruption rate $\eta\in(0,1/2)$, an $\eta$-corrupted
    set of samples is generated as follows.
    First, a set $S$ of $N$ clean labeled examples 
    is drawn from $D$. Given $S$, an adversary 
    replaces at most $\lfloor\eta N\rfloor$ of its elements 
    with arbitrary labeled examples.
    The learner receives the resulting $\eta$-corrupted set of samples as input and 
    aims to output a hypothesis
    $\widehat h:\{\pm1\}^d\to\{\pm1\}$ with small error
    $\err_D(\widehat h)
    =\Pr_{\x\sim U_d}[\widehat h(\x)\neq f(\x)]$
    with respect to the clean distribution.
\end{definition}

Our main result is the following.

\begin{theorem}[Main Result] \label{thm:main-nasty}
    There is an algorithm with the following guarantee.
    Given a corruption bound $\eta\in(0,1/2)$, a confidence
    parameter $\delta\in(0,1)$, and an $\eta$-corrupted sample
    of size
    $N=\poly(d,1/\eta,\log(1/\delta))$
    generated as in Definition~\ref{def:nasty},
    the algorithm runs in time
    $\poly(d,1/\eta,\log(1/\delta))$
    and outputs a hypothesis $\widehat h$ such that, with
    probability at least $1-\delta$,
    $
        \err_D(\widehat h)
        \le O\bigl(\eta\log^5(1/\eta)\bigr).
    $
\end{theorem}

The dependence on the noise rate is information-theoretically optimal up to logarithmic
factors (even in the presence of label noise only).
Our algorithm is improper: its output is an efficiently evaluable
decision list that applies different halfspaces on different regions
of the domain.
In the agnostic setting, our result yields error
$\widetilde{O}(\opt)+\eps$ with probability at least $1-\delta$,
using $\poly(d,1/\eps,\log(1/\delta))$ samples and time.

\paragraph{Learning under Adversarial Label Noise.}
The main ingredient in the proof of \Cref{thm:main-nasty} is
a new algorithm for learning halfspaces under adversarial label
noise. The latter algorithm succeeds for a broader family of
distributions, which we call \emph{regular}
(\Cref{def:regular,th strong learner}).
In particular, if $D_\x=U_d$ and $\opt_D\le\eta$, then
$D$ satisfies our regularity conditions
(\Cref{lm uniform distribution}), and our algorithm achieves
error $O(\eta\log^5(1/\eta))$ (\Cref{th strong learner-uniform}).
This generality is useful in the nasty noise model.
The empirical distribution of the filtered sample
need not have a uniform marginal, but we show that
it satisfies the same regularity conditions
(\Cref{lm filter regular}).

\paragraph{Comparison with Prior Work.}
For the nasty noise model, the robust Chow parameter estimation
algorithm of~\cite{DKS18a}, combined with the guarantees of~\cite{DeDFS14}, 
implies a proper learner under $U_d$
with error
$2^{-\Omega((\log(1/\eta))^{1/3})}$
and running time $\poly(d,1/\eta)$.
More recently,~\cite{CKSV26} gave a proper learner with error
$O(\eta^c)+\eps$ for a universal constant $c\in(0,1)$,
and running time $\poly(d,1/\eps)$.\footnote{As noted in
their Remark~2, the exponent can be made arbitrarily close
to $1/25$.}
Our result improves the dependence on the contamination rate
to nearly linear, while retaining polynomial running time.

At a high level, the algorithm of~\cite{CKSV26} leverages the
structure of halfspaces via a decomposition into influential
coordinates and a regular tail. In contrast, our approach takes a
different perspective. We repeatedly optimize a convex surrogate and use the
second-moment matrix of its mistakes to identify regions on which
the resulting classifier is reliable.

For general halfspaces, our polynomial-time algorithm
under the uniform distribution on the hypercube matches,
up to logarithmic factors, the error guarantees obtained
under Gaussian marginals in the nasty noise
model~\cite{DKS18a} and under logconcave marginals
in the agnostic model~\cite{diakonikolas2026robust}.

\subsection{Preliminaries} \label{ssec:prelims}
Let $\X$ be a space and $D$ be a distribution over $\X$. 
We use $\Pr_{\x\sim D}[\cdot]$ and $\E_{\x\sim D}[\cdot]$ to denote the probability and the expectation under the distribution $D$. By $\x\sim Z$, where $Z$ is a multiset, we mean that $\x$ is drawn from the uniform distribution of the multiset $Z$, counting multiplicities.
Similarly, by $\err_{Z}(h)$, where $Z$ is a multiset of examples in $\mathcal{X}\times \{\pm 1\}$ and $h:\mathcal{X}\to \{\pm 1\}$, we denote the error over the uniform distribution on $Z$, i.e., $\pr_{(\x,y)\sim Z}[h(\x)\neq y]$.
We denote by $U_d$ the uniform distribution over $\{\pm 1\}^d$. For a distribution $D$ of examples $(\x,y)\in \R^d\times \{\pm1\}$ we define by $D_\x$ the marginal distribution on $\x$.

For $\x \in \{\pm 1\}^d$, we use $\bar \x$ to denote $(\x,1) \in \R^{d+1}$.
For a subspace $V \subseteq \R^{d+1}$ , we denote by $\bP_V$ the matrix that projects $\bar \x$ onto $V$.
For a vector $\btheta \in \R^{d+1}$, we use $\norm{\btheta}_2$ to denote its  $\ell_2$ norm. For a matrix $\bA$ we denote by $\|\bA\|_{\op}$ its operator norm $\sup_{\|\bv\|_2=1}\|\bA\bv\|_2$ and by $\|\bA\|_{\mathrm{F}}$ its Frobenius norm. 
For $x\in \R$ we define $(x)_+\eqdef\max(x,0)$.
We use $t_\btheta(\x):=\btheta\cdot\bar\x$ to denote the affine function with a weight vector $\btheta$ and use $h_\btheta(\x) = \sign(t_\btheta(\x))$ to denote the halfspace with a weight vector $\btheta$. In particular, in this paper, we define $\sign(0) = 1$.
For $\btheta=(\w,b)\in \R^{d+1}$ we also define the margin of an example to be  $yt_{\btheta}(\x)$. Note that the Euclidean distance from the decision boundary of the halfspace is $|t_{\btheta}(\x)|/\|\w\|_2$ for $\w\neq \vec{0}$.
For $\btheta \in \R^{d+1}$ and $S \subseteq \{\pm 1\}^d$, we denote by $M_{\btheta,S}=\{(\x,y) \mid \x \in S, y\btheta\cdot\bar\x \le 0\}$ the set of labeled examples from $S$ that are misclassified by $h_\btheta$ or have
zero margin.
Under a distribution $D$ over $\{\pm 1\}^d \times \{\pm 1\}$, we use $\bA_{\btheta,S}=\E_{(\x,y)\sim D}[\Ind\{(\x,y)\in M_{\btheta,S}\}\bar\x\bar\x^\top]$ to denote the second moment matrix weighted by the indicator function $\Ind\{M_{\btheta,S}\}$ under $D$. We leave the dependence of $\bA_{\btheta,S}$ on $D$ implicit.

The notation $\widetilde{O}(\eta)$
suppresses  polynomial factors in $\log(1/\eta)$.

\subsection{Overview of the Algorithm and its Analysis} \label{sec:techniques}

We first describe our algorithm for adversarial label
noise under the uniform distribution on the hypercube.
We then explain how to extend it to the nasty noise model.

We are given sample access to a distribution $D$ over
$\{\pm1\}^d\times\{\pm1\}$ with $D_\x=U_d$ and are
promised that there exists a halfspace $f$ with
$\err_D(f)\le\eta$, for some known $\eta\in(0,1/2)$.
Our goal is to efficiently compute a hypothesis $h$
with $\err_D(h)\le\widetilde O(\eta)$.

For simplicity, we describe the algorithm and its analysis
using population quantities and assume exact hinge-loss
minimization. The formal analysis (\Cref{sec:alg})
handles sampling and optimization errors.

Our algorithm is improper: it outputs a decision list
that uses a halfspace to predict on each selected region.
It proceeds in at most $T=\polylog(1/\eta)$ rounds,
indexed by $i=0,\ldots,T-1$.
In round $i$, it minimizes hinge loss over the currently
unclassified region $S_i$ (initially, $S_0=\{\pm1\}^d$)
to obtain a halfspace $h_i$.
If the predictions of $h_i$ on $S_i$ contribute little
to the total error, the algorithm uses $h_i$ throughout
$S_i$ and terminates.
Otherwise, it identifies a region $G_i\subseteq S_i$,
uses $h_i$ on $G_i$, and continues on
$S_{i+1}=S_i\setminus G_i$.
If it completes all $T$ rounds, it assigns an arbitrary
label on $S_T$.

The choices of $G_i$ must satisfy two requirements.
First, the predictions on each $G_i$ must contribute
at most $\widetilde O(\eta)$ to the total error.
Second, if the algorithm completes all $T$ rounds,
the remaining unclassified region $S_T$ must have
probability mass $O(\eta)$.

The idea of iteratively optimizing a convex surrogate over subsets of the input space 
and selecting  where to use the resulting classifier has previously been used for
distribution-free learning of halfspaces under random
classification noise and Massart noise~\cite{BlumFKV96,DGT19}.
Here we consider adversarial label noise. 
Without restrictions on the input marginal, dimension-independent 
error guarantees are computationally intractable in the agnostic model 
under standard complexity assumptions, even for improper learners.
Our choice of regions uses both the mistakes of the current
classifier and properties of the uniform distribution on the hypercube, and is a
central ingredient of our approach.

\smallskip

\noindent {\bf Halfspace Approximation with a Margin.}
A major difficulty for robustly learning halfspaces under the uniform distribution 
on the hypercube 
is that a linear projection can put substantial probability on a single value. 
Therefore, a narrow slab around a hyperplane need not
have small probability mass. 
Our analysis uses an approximation of $f$ by another halfspace
whose defining affine form is bounded away from zero on most
of the cube. 
The existence of such an approximation is shown in 
Lemma~\ref{lm large margin approximation},
which follows from~\cite{DeDFS14}.
For every $0< \eps <1/2$, there exists
$\widetilde{\btheta}\in\R^{d+1}$ such that
\begin{equation} \label{eqn:margin-approximation}
\|\widetilde{\btheta}\|_2\le
W(\eps) = \exp(O(\log^3(1/\eps))),
\qquad
\Pr_{\bx\sim U_d}
[f(\bx)t_{\widetilde{\btheta}}(\bx)<1]\le\eps,
\end{equation}
where $\bar{\bx}=(\bx,1)$,
$t_{\widetilde{\btheta}}(\bx)=\widetilde{\btheta}\cdot\bar{\bx}$, and
$h_{\widetilde{\btheta}}(\bx)=\sgn(t_{\widetilde{\btheta}}(\bx))$.
Thus, except on an $\eps$-fraction of the cube,
$h_{\widetilde{\btheta}}$ agrees with $f$ and
$|t_{\widetilde{\btheta}}(\bx)|\ge1$.
Writing $\widetilde{\btheta}=(\w,b)$, if $\w\neq\vec{0}$,
these points lie at Euclidean distance at least
$1/\norm{\w}_2\ge1/W(\eps)$ from the hyperplane
$\w\cdot\bx+b=0$.

Throughout, we take $\eps=\eta$, so that
$h_{\widetilde{\btheta}}$ has 0-1 error at most
$\eta+\eps= 2\eta$ under $D$.
The algorithm does not compute $\widetilde{\btheta}$.
In the analysis, it suffices to show that unclassified
points satisfying $|t_{\widetilde{\btheta}}(\bx)|\ge1$ have total
probability $O(\eta)$, since
$\Pr_{\bx\sim U_d}[|t_{\widetilde{\btheta}}(\bx)|<1]\le\eps$.
The upper bound $W(\eps)$ on the $\ell_2$-norm of $\widetilde{\btheta}$ 
is used to bound from above the number of rounds of the algorithm.

\smallskip

\noindent {\bf Selecting Regions for the Hinge-loss Minimizer.} 
At round $i$, let $\btheta^{*(i)}$ minimize the population
hinge loss $\mathcal L_{D,S_i}$
(Definition~\ref{def:hinge}), and let
$h_i(\bx)=\sgn(t_{\btheta^{*(i)}}(\bx))$.
Define
\[
M_i\eqdef M_{\btheta^{*(i)},S_i}
=
\{(\bx,y):\bx\in S_i,\;
y\,t_{\btheta^{*(i)}}(\bx)\le0\}.
\]
The set $M_i$ contains every classification error
of $h_i$ on $S_i$.

Let $\tau>0$ be a stopping error threshold, to be chosen later.
If $\Pr_{(\bx,y)\sim D}[(\bx,y)\in M_i]\le\tau$,
we use $h_i$ on all of $S_i$ and terminate.
The contribution of $S_i$ to the 0-1 
error is then at most $\tau$.

Suppose instead that
$\Pr_{(\bx,y)\sim D}[(\bx,y)\in M_i]>\tau$.
Even though $h_i$ may make many mistakes on $S_i$,
the points in $M_i$ contribute only an
$\widetilde O(\eta)$ fraction of the overall second
moment of $t_{\widetilde{\btheta}}$.
To formalize this property, define
\[
\bA_i
\eqdef
\E_{(\bx,y)\sim D}
\left[
\Ind\{(\bx,y)\in M_i\}\,
\bar{\bx}\bar{\bx}^{\top}
\right].
\]
We claim that
\begin{equation}\label{eqn:quadratic-form-Ai}
\widetilde{\btheta}^\top\bA_i\widetilde{\btheta}
=
\E_{(\bx,y)\sim D}
\left[
\Ind\{(\bx,y)\in M_i\}\,
t_{\widetilde{\btheta}}(\bx)^2
\right]
\le
\widetilde O(\eta)\,\|\widetilde{\btheta}\|_2^2.
\end{equation}
Here, $\|\widetilde{\btheta}\|_2^2
=\E_{\bx\sim U_d}[t_{\widetilde{\btheta}}(\bx)^2]$
is the overall second moment of $t_{\widetilde{\btheta}}$.

To explain \eqref{eqn:quadratic-form-Ai}, first note that
an example satisfying $y\,t_{\widetilde{\btheta}}(\bx)\le0$
must satisfy either $y\neq f(\bx)$ or
$f(\bx)t_{\widetilde{\btheta}}(\bx)<1$.
The error bound for $f$ and
\eqref{eqn:margin-approximation} therefore give
$
\Pr_{(\bx,y)\sim D}
\left[\bx\in S_i,\;y\,t_{\widetilde{\btheta}}(\bx)\le0\right]
\le\eta+\eps.
$
To see why hinge-loss minimization helps, consider
perturbing $\btheta^{*(i)}$ in the direction of
$\widetilde{\btheta}$.
On examples in $M_i$ with positive margin under
$\widetilde{\btheta}$, the hinge loss decreases.
It can increase only on examples with negative
margin under $\widetilde{\btheta}$. 
By optimality of $\btheta^{*(i)}$, the expected
decrease cannot exceed the expected increase
(\Cref{lm hinge minimization}). 
Using this observation, we show in \Cref{lm low energy}
that, for any cutoff $L>0$, the expectation in
\eqref{eqn:quadratic-form-Ai} is at most
$2L^2(\eta+\eps)$ plus twice the contribution to the
second moment from points in $S_i$ where
$|t_{\widetilde{\btheta}}(\bx)|>L$.

Concentration under the uniform distribution on the cube
implies that values of $|t_{\widetilde{\btheta}}(\bx)|$ much
larger than $\|\widetilde{\btheta}\|_2$ are exponentially unlikely.
In particular, taking
$L=C\|\widetilde{\btheta}\|_2\sqrt{\log(1/\eta)}$
for a sufficiently large constant $C$ bounds the
contribution from points where $|t_{\widetilde{\btheta}}(\bx)|>L$
by $O(\eta\log(1/\eta))\allowbreak\|\widetilde{\btheta}\|_2^2$
(\Cref{lm uniform distribution}).
For this choice of $L$, we also have
$
2L^2(\eta+\eps)
=
O(\eta\log(1/\eta))\|\widetilde{\btheta}\|_2^2,
$
since $\eps=\eta$.
Adding the two contributions gives
\eqref{eqn:quadratic-form-Ai}.

Note that the algorithm can estimate $\bA_i$ from
$\btheta^{*(i)}$, $S_i$, and labeled examples,
without knowing $\widetilde{\btheta}$.

We next explain how to use the matrix $\bA_i$ to select a region
$G_i\subseteq S_i$ on which $h_i$ contributes
little to the error.
By definition, for {\em any} $\bu\in\R^{d+1}$, the quantity
$\bu^\top\bA_i\bu$ is the second moment of
$\bu\cdot\bar{\bx}$ contributed by the examples in $M_i$. 
Markov's inequality gives, for every $K>0$,
\[
\Pr_{(\bx,y)\sim D}
\left[
(\bx,y)\in M_i,\;
(\bu\cdot\bar{\bx})^2>K\,\bu^\top\bA_i\bu
\right]
\le \frac{1}{K} \;.
\]
Thus, using $h_i$ on the part of $S_i$ outside the slab
$(\bu\cdot\bar{\bx})^2\le K\,\bu^\top\bA_i\bu$
contributes at most $1/K$ to the total error.

Additionally, the choice of $\bu$ must allow us to make progress
on the unclassified region.
The bound in \eqref{eqn:quadratic-form-Ai} suggests
considering $\bu=\widetilde{\btheta}$.
For example, in the first round, using $h_0$ on the
points satisfying
$|t_{\widetilde{\btheta}}(\bx)|>\|\widetilde{\btheta}\|_2/4$
would contribute only $\widetilde O(\eta)$ to the total
error, while every remaining point would satisfy
$|t_{\widetilde{\btheta}}(\bx)|\le\|\widetilde{\btheta}\|_2/4$.
The challenge is to obtain such control on the
unclassified region without knowing $\widetilde{\btheta}$.

\smallskip

\noindent {\bf Ellipsoidal Regions and Scores.}
We want to find an efficiently computable region $S_{i+1}\subseteq S_i$
on which
\[
t_{\widetilde{\btheta}}(\bx)^2
\le K\,\widetilde{\btheta}^\top\bA_i\widetilde{\btheta}
\le K\,\widetilde O(\eta)\,\|\widetilde{\btheta}\|_2^2,
\]
where the second inequality follows from
\eqref{eqn:quadratic-form-Ai}.
Since $\widetilde{\btheta}$ is unknown, we impose the stronger
condition
\begin{equation}\label{eqn:slab-condition}
(\bu\cdot\bar{\bx})^2
\le K\,\bu^\top\bA_i\bu
\qquad\text{for every }\bu\in\R^{d+1}.
\end{equation}
Clearly, every point satisfying the above condition also satisfies
the desired inequality for $\bu=\widetilde{\btheta}$.

\begin{figure}[h]
    \centering
\begingroup
\providecommand{\btheta}{{\boldsymbol{\theta}}}\providecommand{\bA}{\mathbf{A}}\providecommand{\bx}{\mathbf{x}}\definecolor{scoreSlab}{HTML}{385D85}\definecolor{scoreEllipse}{HTML}{216759}\definecolor{scoreHinge}{HTML}{924525}\begin{tikzpicture}[
  x=1cm, y=1cm, font=\small, >=stealth, line cap=round,
  every node/.style={inner sep=2pt},
  slab edge/.style={scoreSlab, densely dashed, line width=.65pt},
  normal/.style={->, line width=1.2pt}
]
\fill[scoreSlab!7] (-5.75,-2.30) rectangle (6.05,2.30);
  \begin{scope}[cm={2.85,0,.70,1.13,(0,0)}]
    \filldraw[fill=scoreEllipse!17, draw=scoreEllipse, line width=1pt]
      (0,0) circle[radius=1cm];
  \end{scope}

\draw[slab edge] (-5.75, 1.28) -- (6.05, 1.28);
  \draw[slab edge] (-5.75,-1.28) -- (6.05,-1.28);
  \draw[scoreSlab, densely dotted, line width=.65pt]
    (-5.75,0) -- (6.05,0);
  \node[scoreSlab, anchor=south east] at (6.02,1.33)
    {$\widetilde{\btheta}\cdot\bar{\bx}=\sqrt{K\widetilde{\btheta}^{\top}\bA_i\widetilde{\btheta}}$};
  \node[scoreSlab, anchor=north west] at (-5.72,-1.33)
    {$\widetilde{\btheta}\cdot\bar{\bx}=-\sqrt{K\widetilde{\btheta}^{\top}\bA_i\widetilde{\btheta}}$};
  \node[scoreSlab, anchor=north west] at (-5.72,-.03)
    {$\widetilde{\btheta}\cdot\bar{\bx}=0$};

\draw[scoreHinge, line width=.95pt]
    (-5.65,1.808) -- (5.85,-1.872)
    node[pos=.91, sloped, below=2pt] {};
  \draw[normal, scoreHinge] (-3.10,.992) -- ++(.224,.70)
    node[anchor=south east] {$\btheta^{*(i)}$};

\draw[scoreSlab, line width=.55pt] (.16,0) -- (.16,.16) -- (0,.16);
  \draw[normal, scoreSlab] (0,0) -- (0,.94)
    node[pos=.78, left=2pt] {$\widetilde{\btheta}$};

  \node[scoreEllipse, align=center] at (1.55,.51)
    {Defer\\[-1pt]$\ell_{\bA_i}(\bx)\le K$};
\node[anchor=west, align=left] at (3.55,.52)
    {Predict with $h_i$\\[-1pt]$\ell_{\bA_i}(\bx)>K$};
\end{tikzpicture}\endgroup
 \caption{Illustration of the regions of large ellipsoidal score $\mathcal{R}_i\eqdef\{\x: \ell_{\bA_i}(\x)>K\}$.
Note that by definition of $\ell_{\bA_i}$  all $\x\in \R^d$ with large score under $\widetilde{\btheta}$ (they are outside a slab) have also large $\ell_{\bA_i}(\x)$ and belong in $\mathcal{R}_i$. 
However, additional points may also lie in that region.  
    }
    
\label{fig:score-regions}
\end{figure}
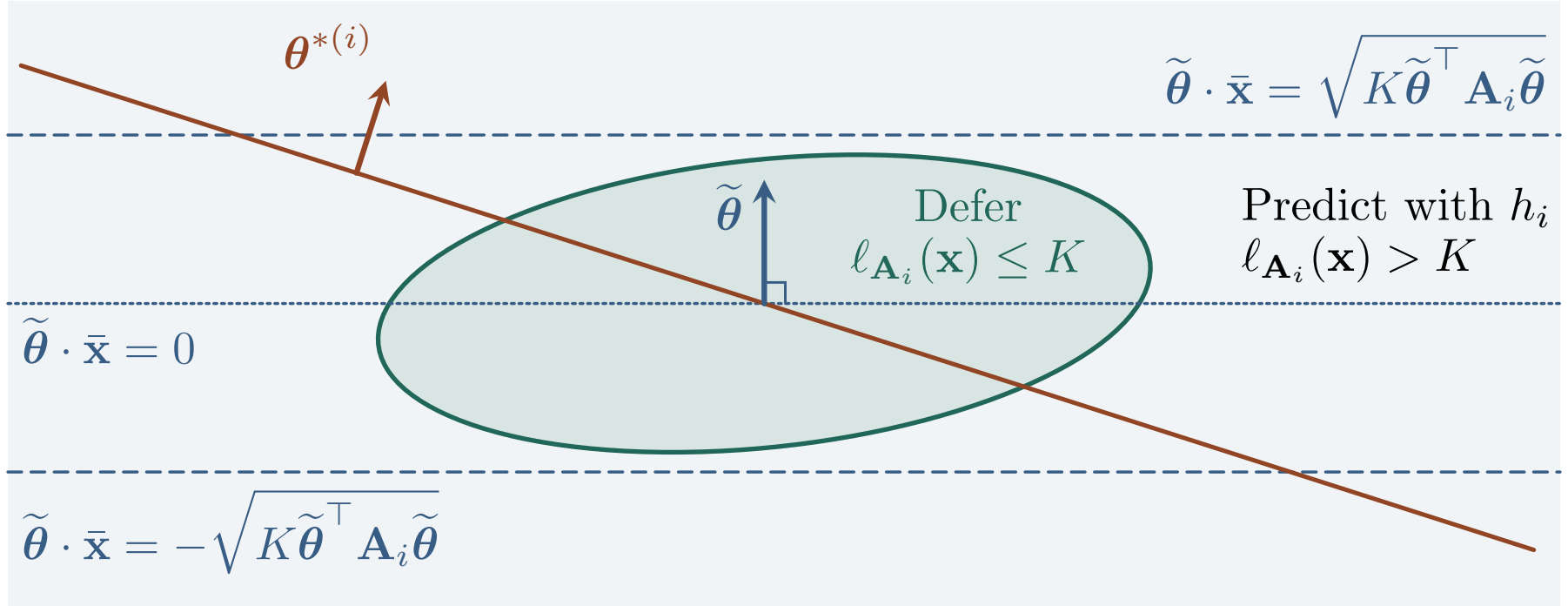

We express the intersection of these slabs using
the \emph{ellipsoidal score}
(Definition~\ref{def score})
\[
\ell_{\bA_i}(\bx)
\eqdef
\sup_{\bu:\,\bu^\top\bA_i\bu\le1}
(\bu\cdot\bar{\bx})^2.
\]
The condition $\ell_{\bA_i}(\bx)\le K$ is equivalent
to satisfying the slab inequality for every $\bu$.
For invertible $\bA_i$, the score equals
$\bar{\bx}^{\top}\bA_i^{-1}\bar{\bx}$,
so its sublevel sets are ellipsoidal regions.
The above definition also covers singular matrices.
We refer the reader to \Cref{fig:score-regions} for a pictorial representation of regions with large $\ell_{\bA_i}$ score. 

\smallskip

\noindent {\bf Bounding the Error per Round.} 
We first consider leaving
$S_{i+1}=S_i\cap\{\bx:\ell_{\bA_i}(\bx)\le K\}$
unclassified and using $h_i$ on
$G_i=S_i\setminus S_{i+1}$.
We now analyze this choice of regions; the resulting
error bound will motivate a restriction of the score. 
Within $S_i$, a point belongs to $G_i$ if it violates
the slab inequality for at least one direction $\bu$.
The error bound derived above holds for each fixed direction. 
To bound the error for the union, we need a stronger argument. 
Instead, we use the identity (see proof of Lemma~\ref{lm score})
\[
\E_{(\bx,y)\sim D}
\left[
\Ind\{(\bx,y)\in M_i\}\,
\ell_{\bA_i}(\bx)
\right]
=
\operatorname{rank}(\bA_i)
\le d+1.
\]
For invertible $\bA_i$, the expectation equals
$\operatorname{tr}(\bA_i^{-1}\bA_i)=d+1$
by the definition of $\bA_i$.

Every error of $h_i$ on $G_i$ belongs to $M_i$
and has $\ell_{\bA_i}(\bx)>K$.
Markov's inequality therefore gives
\begin{equation}\label{eqn:full-error-bound}
\Pr_{(\bx,y)\sim D}
\left[\bx\in G_i,\;h_i(\bx)\neq y\right]
\le \frac{d+1}{K}.
\end{equation}
This argument uses only the definition of $\bA_i$
and the fact that $M_i$ contains the errors of $h_i$
on $S_i$.

To appropriately choose the value of the parameter $K$, 
we need to balance two conflicting goals: a small error
contribution from $G_i$ and a small upper bound on 
the value of 
$|t_{\widetilde{\btheta}}(\bx)|$ for $\bx\in S_{i+1}$.
The error contributed by $G_i$ is at most $(d+1)/K$,
while every point in $S_{i+1}$ satisfies
$t_{\widetilde{\btheta}}(\bx)^2\le K\,\widetilde{\btheta}^\top\bA_i\widetilde{\btheta}$.
Thus, increasing the value of $K$ improves the error bound on
$G_i$, but weakens the bound on $|t_{\widetilde{\btheta}}(\bx)|$
for points that remain unclassified.
To determine an appropriate choice of $K$, 
we next explain how to iterate this construction.

\smallskip

\noindent {\bf Iterating the Construction.}
Let $R_0=W(\eps)$ and $R_i=R_0/4^i$.
For this construction, we aim to establish
\begin{equation}\label{eqn:guarantee-on-Si}
|t_{\widetilde{\btheta}}(\bx)|\le R_i
\qquad\text{for every }\bx\in S_i,\quad i\ge1.
\end{equation}
In the first round, set
$S_1=S_0\cap\{\bx:\ell_{\bA_0}(\bx)\le K\}$.
For every $\bx\in S_1$, we have 
\[
t_{\widetilde{\btheta}}(\bx)^2
\le K\,\widetilde{\btheta}^\top\bA_0\widetilde{\btheta}
\le K\,\widetilde O(\eta)\,R_0^2.
\]
The first inequality follows from the fact that 
$\ell_{\bA_0}(\bx)\le K$ for all $\bx \in S_1$, and the second from
\eqref{eqn:quadratic-form-Ai} and the fact that 
$\|\widetilde{\btheta}\|_2\le R_0$ (since $\widetilde{\btheta}$ satisfies Lemma~\ref{lm large margin approximation}).
Choosing $K$ so that the right-hand side is at most
$R_0^2/16$ gives
$|t_{\widetilde{\btheta}}(\bx)|\le R_0/4=R_1$ on $S_1$,
establishing \eqref{eqn:guarantee-on-Si} for $i=1$.

Now suppose that \eqref{eqn:guarantee-on-Si} holds for
some $i\ge1$.
Hinge-loss optimality of $\btheta^{*(i)}$, together with
$|t_{\widetilde{\btheta}}(\bx)|\le R_i$ on $S_i$, implies that
$\widetilde{\btheta}^\top\bA_i\widetilde{\btheta}$ is at most $2R_i^2$ times
the probability of examples in $S_i$ satisfying
$y\,t_{\widetilde{\btheta}}(\bx)\le0$
(\Cref{lm low energy}).
This probability is at most $\eta+\eps=O(\eta)$,
as shown above, so
$\widetilde{\btheta}^\top\bA_i\widetilde{\btheta}\le C\eta R_i^2$
for an absolute constant $C>0$.

Every point in $S_{i+1}$ satisfies
\eqref{eqn:slab-condition}.
Taking $\bu=\widetilde{\btheta}$ and choosing $K$ also to satisfy
$C\eta K\le1/16$, we obtain
\[
|t_{\widetilde{\btheta}}(\bx)|
\le \sqrt{K\,\widetilde{\btheta}^\top\bA_i\widetilde{\btheta}}
\le \sqrt{C\eta K}\,R_i
\le R_i/4
=R_{i+1}.
\]
This establishes \eqref{eqn:guarantee-on-Si}
for round $i+1$.

Taking $K$ to be a sufficiently small constant multiple
of $1/(\eta\log(1/\eta))$ satisfies the requirements
for both the first and subsequent rounds.
We take $T=O(\log W(\eps))$ large enough that $R_T<1$. 
If this construction continues for all $T$ rounds, then
\eqref{eqn:guarantee-on-Si} gives
$S_T\subseteq\{\bx:|t_{\widetilde{\btheta}}(\bx)|<1\}$.
By \eqref{eqn:margin-approximation},
$\Pr_{\bx\sim U_d}[|t_{\widetilde{\btheta}}(\bx)|<1]\le\eps$.
Therefore, the unclassified region $S_T$ has probability
mass at most $\eps=O(\eta)$.

\smallskip

\noindent {\bf Dimension Reduction Using Small Eigenvalues.}
With the preceding choice of $K$, the error bound
per round is $(d+1)\widetilde O(\eta)$.
To remove the dependence on $d$, we restrict the
directions used in the ellipsoidal score.
For an $r$-dimensional subspace
$V_i\subseteq\R^{d+1}$, define
\begin{equation}\label{eqn:restricted-score}
\ell_i(\bx)
\eqdef \ell_{\bA_i,V_i}(\bx)
=
\sup_{\substack{\bu\in V_i\\
                 \bu^\top\bA_i\bu\le1}}
(\bu\cdot\bar{\bx})^2.
\end{equation}
Our final algorithm will use $h_i$ on
$G_i=S_i\cap\{\bx:\ell_i(\bx)>K\}$
and leave
$S_{i+1}=S_i\cap\{\bx:\ell_i(\bx)\le K\}$
unclassified.
For any choice of $V_i$, Lemma~\ref{lm score}
bounds the error contribution of $G_i$ by $r/K$.

We choose $r=O(\log(1/\eta))$ as in \Cref{def:regular}
and take $V_i$ to be the span of the eigenvectors
corresponding to the $r$ smallest eigenvalues of $\bA_i$. 
For our choices of $r$ and $\tau$, concentration
on the cube gives
$\Pr_{\bx\sim U_d}[\norm{\bP_{V_i}\bar{\bx}}_2^2
\le r/2]\le\tau/2$ (\Cref{lm anti concentration}).
Since $\Pr_D[M_i]>\tau$ in any round that does not
terminate, every eigenvalue of $\bA_i$ on
$V_i^\perp$ is at least $\tau/4$
(\Cref{lm error to dimension}). 
Writing $\bP_{V_i}$ for the orthogonal projection
onto $V_i$, we therefore obtain
\begin{equation}\label{eqn:theta-outside-Vi}
\|(\bI-\bP_{V_i})\widetilde{\btheta}\|_2^2
\le (4/\tau) \,\widetilde{\btheta}^\top\bA_i\widetilde{\btheta}.
\end{equation}
Thus, the upper bound on $\widetilde{\btheta}^\top\bA_i\widetilde{\btheta}$
also bounds the norm of the component of $\widetilde{\btheta}$
outside $V_i$.

The use of the second-moment matrix of the examples
violating a margin constraint also appears in
\cite{DiakonikolasKM19} in the context of agnostically
learning halfspaces with a margin. There, the top
eigenvectors are used to update the current hypothesis,
whereas here we use the bottom eigenvectors to determine
the region on which to predict with it.

\smallskip

\noindent {\bf A Quasipolynomial-Time Proper Learner.}
The preceding ideas also give a proper learner with
error $\widetilde O(\eta)$ and running time
$\poly(d)\,2^{\polylog(1/\eta)}$.
The algorithm recursively searches over balls in
parameter space. Given a ball containing
$\widetilde{\btheta}$, we minimize hinge loss over
the ball. If the resulting classifier has large error,
we enumerate possible corrections to the minimizer
in a low-dimensional subspace. For one of these
corrections, a ball of half the radius centered at
the updated vector contains $\widetilde{\btheta}$.

To get a polynomial-time algorithm, we need to avoid
this enumeration. Our approach is to use the subspace
$V_i$ to identify a region on which we can reliably
predict with the current halfspace.

\smallskip

\noindent {\bf Maintaining Progress After Dimension Reduction.}
For $\bx\in S_{i+1}$, the condition $\ell_i(\bx)\le K$
only controls the contribution of
$\bP_{V_i}\widetilde{\btheta}$ to
$t_{\widetilde{\btheta}}(\bx)$.
The pointwise bound in \eqref{eqn:guarantee-on-Si}
therefore need not hold. 
We instead show that, on each unclassified region
$S_i$, the function $t_{\widetilde{\btheta}}$ can be approximated
by an affine form whose coefficient vector has
small norm.
Specifically, there exists $\bu^{(i)}\in\R^{d+1}$ such that
\begin{equation}\label{eqn:approximation-on-Si}
\|\bu^{(i)}\|_2\le R_i,
\qquad
|t_{\widetilde{\btheta}}(\bx)-\bu^{(i)}\cdot\bar{\bx}|\le R_i
\quad\text{for every }\bx\in S_i.
\end{equation}
Initially, this holds with $R_0=W(\eps)$ and
$\bu^{(0)}=\widetilde{\btheta}$.
Like $\widetilde{\btheta}$, the vectors $\bu^{(i)}$ are used only
in the analysis.

This condition suffices to repeat the argument.
The norm bound on $\bu^{(i)}$ and
\eqref{eqn:approximation-on-Si} allow us to bound
the contribution of the tail to the second moment
of $t_{\widetilde{\btheta}}$ on $S_i$, as before,
with $R_i$ in place of $\|\widetilde{\btheta}\|_2$.
Combining this with hinge-loss optimality gives
$\widetilde{\btheta}^\top\bA_i\widetilde{\btheta}
\le O(\eta\log(1/\eta))R_i^2$
(\Cref{lm good region tail} and \Cref{lm low energy}).

We choose
$
\tau=\Theta\!\left(\eta\log(1/\eta)\right)$ and 
$K=\Theta\!\left(\frac{1}{\eta\log(1/\eta)}\right),
$
with suitable universal constants.
We show (Lemma~\ref{lm one step}) that
\eqref{eqn:approximation-on-Si} is preserved with
$\bu^{(i+1)}=(\bI-\bP_{V_i})\widetilde{\btheta}$ and 
$R_{i+1}=R_i/4$.

With these parameter choices, \eqref{eqn:theta-outside-Vi}
gives $\norm{\bu^{(i+1)}}_2\le R_i/4$, while the condition 
$\ell_i(\bx)\le K$ bounds the approximation error
$|(\bP_{V_i}\widetilde{\btheta})\cdot\bar{\bx}|$
by $R_i/4$ on $S_{i+1}$.
Since $r=O(\log(1/\eta))$, the error contribution
of $G_i$ is at most $r/K=\widetilde O(\eta)$.

\smallskip
\noindent {\bf Remaining Mass and Total Error.}
If the algorithm has not terminated earlier, then after
$T=O(\log^3(1/\eta))$ rounds, the approximation guarantee
in \eqref{eqn:approximation-on-Si} and concentration
under $U_d$ (\Cref{lm good region tail}) imply that the points 
in $S_T$ with $|t_{\widetilde{\btheta}}(\bx)|\ge1$ have total
probability $O(\eta)$.
The points with $|t_{\widetilde{\btheta}}(\bx)|<1$ have total
probability at most $\eps$ by
\eqref{eqn:margin-approximation}.
Thus, $S_T$ has probability mass $O(\eta)$.

If the algorithm terminates early, its hypothesis on
the remaining region contributes at most $\tau$ to the
total error.
Otherwise, we predict arbitrarily on $S_T$, contributing
at most $O(\eta)$.
Summing the error contributions over the disjoint
regions gives
\[
\Pr_{(\bx,y)\sim D}[h(\bx)\neq y]
\le T\,\frac{r}{K}+\tau+O(\eta)
=\widetilde O(\eta).
\]

\smallskip
\noindent {\bf Outlier-Robust Algorithm.}
Although we have described our algorithm for adversarial label
noise under the uniform distribution on the hypercube, we show
in \Cref{sec:alg} that it works for a broader class of
distributions, which we call \emph{regular}
(\Cref{def:regular}). This generality allows us to extend
our algorithm to the nasty noise model using standard techniques
from robust statistics.

Specifically, our analysis only requires three properties of the
underlying distribution: the large-margin approximation property,
subspace anti-concentration, and a bound on the contribution of
the tails to the second moment in every direction.
The first two properties are bounds on the probabilities of
certain events and are therefore preserved, up to an additive
$O(\eta)$, under an $O(\eta)$-fraction of corruptions.
On the other hand, even a small fraction of outliers can
substantially increase the second moment in a given direction,
invalidating our upper bound on
$\widetilde{\btheta}^\top\bA_i\widetilde{\btheta}$.

Since we only need to control the contribution of the tails
to the second moment, a standard filtering algorithm suffices.
Specifically, we can efficiently remove an $O(\eta)$-fraction
of the examples so that the second moment of the empirical
$\x$-marginal in every unit direction is at most
$1+O(\eta\log(1/\eta))$ (\Cref{fact covfiltering}).
To see why this suffices, fix a unit vector $\v$.
For a sufficiently large constant $C$, the remaining
uncorrupted examples with
$\abs{\v\cdot\x}<C\sqrt{\log(1/\eta)}$
already contribute at least $1-O(\eta\log(1/\eta))$
to the second moment in direction $\v$.
Moreover, this holds with high probability
simultaneously for all unit vectors $\v$.
Thus, the contribution of the tail is at most
$O(\eta\log(1/\eta))$, as required.

In \Cref{sec:outlier-robust}, we show that the empirical
distribution of the filtered sample is regular
(\Cref{lm filter regular}). 
Applying our algorithm to this empirical distribution
and using uniform convergence on the original clean
sample gives \Cref{thm:main-nasty}.

\section{Efficient Agnostic Learner}\label{sec:alg}

In this section, we give an efficient algorithm for learning halfspaces
in the presence of adversarial label noise.
Although our focus is on the uniform distribution over the hypercube,
we establish our learning guarantee for a more general family of distributions.
This generality will be useful in the next section, where we apply
the same algorithm to the empirical distribution of a filtered sample
to obtain our main result for the nasty noise model.

\begin{definition}[$(\eta,B)$-regular distribution]\label{def:regular}
    Let $\widetilde{\btheta} \in \R^{d+1}$, $\eta \in (0,1)$,
    and $B>4$. Let $r=\min\{d+1,\lceil CB^2\rceil\}$,
    where $C>0$ is a sufficiently large universal constant.
    We say that a distribution $D$ over $\{\pm 1\}^d \times \{\pm 1\}$
    is $(\eta,B)$-regular with respect to $\widetilde{\btheta}$
    if the following properties hold.
    \begin{enumerate}[label=(\roman*),leftmargin=*]
        \item $\Pr_{(\x,y)\sim D}
        [y\widetilde{\btheta}\cdot\bar\x<1] \le \eta$.
        \item For every unit vector $\bv \in \R^d$,
        $\E_{\x\sim D_\x}[(\bv\cdot\x)^2
        \Ind\{\abs{\bv\cdot\x}>B/2\}] \le \eta B^2/4$.
        \item For every $r$-dimensional subspace $V\subseteq\R^{d+1}$,
        $\Pr_{\x \sim D_\x}[\norm{\bP_V\bar\x}_2^2 \le r/2]
        \le \eta B^2$.
    \end{enumerate}
\end{definition}

Our algorithm and its analysis rely on three properties of the
labeled distribution.
Property (i) guarantees that, with probability at least $1-\eta$
over $(\x,y)\sim D$, the halfspace
$h_{\widetilde{\btheta}}(\x)=\sgn(\widetilde{\btheta}\cdot\bar\x)$
correctly classifies $\x$ with margin at least one. 
The other two properties concern only the marginal $D_\x$.
Consider any unit vector $\bv$. By (ii), points $\x$ with
$\abs{\bv\cdot\x}>B/2$ contribute at most $O(\eta B^2)$
to the second moment of $\bv\cdot\x$.
Property (iii) is an anti-concentration condition.
If we project $\bar\x$ onto any fixed $r$-dimensional subspace,
the resulting vector has squared norm greater than $r/2$
with probability at least $1-\eta B^2$.

Our learning guarantee for regular distributions is the following.

\begin{theorem}[Semi-Agnostically Learning Halfspaces under Regular Distributions]
\label{th strong learner}
Let $\eta\in(0,1)$, $B>4$, and $W>1$.
Let $D$ be a distribution over $\{\pm1\}^d\times\{\pm1\}$
that is $(\eta,B)$-regular with respect to some
$\widetilde{\btheta}\in\R^{d+1}$ with
$\|\widetilde{\btheta}\|_2\le W$.
Given $\eta,B,W$, a confidence parameter $\delta\in(0,1)$,
and sample access to $D$, \Cref{alg main} has sample and
computational complexity
$\poly(d,1/\eta,\log(1/\delta),\log(BW))$
and outputs, with probability at least $1-\delta$,
a hypothesis $\widehat h$ satisfying
$
    \err_D(\widehat h)
    \le O\!\left(\eta B^4\log(BW)\right).
$
\end{theorem}

\paragraph{Regularity of the Uniform Distribution on the Hypercube.}
We now apply \Cref{th strong learner} to the problem of
agnostically learning halfspaces under the uniform distribution
on the hypercube. To this end, we establish the following proposition.

\begin{proposition}[Regularity of $U_d$]
\label{lm uniform distribution}
Let $\eta\in(0,1/2)$ and let $D$ be a distribution over
$\{\pm 1\}^d\times\{\pm 1\}$ such that $D_\x=U_d$
and $\opt_D\le\eta$.
Then there exists $\widetilde{\btheta}\in\R^{d+1}$ with
$\|\widetilde{\btheta}\|_2\le\exp(O(\log^3(1/\eta)))$
such that $D$ is $(2\eta,B)$-regular with respect to
$\widetilde{\btheta}$, where $B=O(\sqrt{\log(1/\eta)})$.
\end{proposition}

We briefly explain why the three conditions of \Cref{def:regular}
hold and defer the full proof of \Cref{lm uniform distribution}
to \Cref{app uniform distribution}.

The first condition follows from the following large-margin
approximation result, which is implicit in
\cite{DeDFS14}.
We give the short proof in \Cref{app large margin approximation}.

\begin{lemma}[Halfspace Approximation with a Margin]
\label{lm large margin approximation}
There is a universal constant $C_0>0$ such that the following holds.
For every halfspace $f:\{\pm1\}^d\to\{\pm1\}$ and every
$\eps\in(0,1/2)$, there exists $\widetilde{\btheta}\in\R^{d+1}$
satisfying
\[
    \|\widetilde{\btheta}\|_2
    \le W(\eps)
    \eqdef \exp\!\left(C_0\log^3(1/\eps)\right)
    \qquad\text{and}\qquad
    \Pr_{\x\sim U_d}
    \left[f(\x)t_{\widetilde{\btheta}}(\x)<1\right]
    \le \eps.
\]
\end{lemma}

Indeed, let $f$ be a halfspace with $\err_D(f)\le\eta$.
Applying \Cref{lm large margin approximation} to $f$ with
$\eps=\eta$, we obtain a vector $\widetilde{\btheta}$ with
$\|\widetilde{\btheta}\|_2\le W(\eta)$ such that
\[
    \Pr_{(\x,y)\sim D}
    [y t_{\widetilde{\btheta}}(\x)<1]
    \le \err_D(f)
    + \Pr_{\x\sim U_d}
    [f(\x)t_{\widetilde{\btheta}}(\x)<1]
    \le 2\eta,
\]
as desired.

The second and third conditions of \Cref{def:regular} follow
from standard concentration inequalities on the hypercube.
For the second condition, integrating the tail bound given by
Hoeffding's inequality yields the desired guarantee for
$B=O(\sqrt{\log(1/\eta)})$.
For the third condition, observe that for any $r$-dimensional
subspace $V$ of $\R^{d+1}$, we have
$\E_{\x\sim U_d}[\norm{\bP_V\bar\x}_2^2]=r$.
The following lemma shows that the probability that this
random variable falls below half its expectation is
exponentially small in $r$.

\begin{lemma}[Subspace Norm Anti-concentration]
\label{lm anti concentration}
For every $r\in[d+1]$ and every $r$-dimensional subspace
$V$ of $\R^{d+1}$, we have
$
    \Pr_{\x\sim U_d}
    [\norm{\bP_V\bar\x}_2^2\le r/2]
    \le C\exp(-cr),
$
where $C,c>0$ are universal constants.
\end{lemma}

We defer the proof of \Cref{lm anti concentration}
to \Cref{app anti concentration}.
Taking $B$ to be a sufficiently large constant multiple of
$\sqrt{\log(1/\eta)}$ gives the third condition
of \Cref{def:regular}.

Combining \Cref{th strong learner} with
\Cref{lm uniform distribution} with the bounds
$B^4=O(\log^2(1/\eta))$ and
$\log(BW(\eta))=O(\log^3(1/\eta))$,
we obtain the following corollary.

\begin{corollary}[Semi-Agnostically Learning Halfspaces under the
Uniform Distribution on the Hypercube]
\label{th strong learner-uniform}
Let $\eta\in(0,1/2)$ and let $D$ be a distribution over
$\{\pm1\}^d\times\{\pm1\}$ such that $D_\x=U_d$
and $\opt_D\le\eta$.
There is an algorithm that, given $\eta$, a confidence parameter
$\delta\in(0,1)$, and sample access to $D$, uses
$n=\poly(d,1/\eta,\log(1/\delta))$ samples, runs in
$\poly(n,d)$ time, and outputs, with probability at least
$1-\delta$, a hypothesis $\widehat h$ satisfying
$
    \err_D(\widehat h)\le O(\eta\log^5(1/\eta)).
$
\end{corollary}

\paragraph{Learning Algorithm and Overview.} 
The pseudocode of our learning algorithm is given in \Cref{alg main}.
The algorithm is given sample access to a distribution $D$
that is $(\eta,B)$-regular with respect to some unknown
$\widetilde{\btheta}\in\R^{d+1}$ with
$\|\widetilde{\btheta}\|_2\le W$
and runs for at most $T=O(\log(BW))$ rounds.

In round $i$, the algorithm draws a fresh sample from $D$
and computes an approximate minimizer $\btheta^{*(i)}$
of the empirical hinge loss (\Cref{def:hinge}) over the
currently unclassified region $S_i$ (Line~\ref{line:hinge}).
Let $h_i=h_{\btheta^{*(i)}}$ be the resulting halfspace
and let $M_i$ be the set of examples in $S_i$ with
nonpositive signed margin (Line~\ref{line:mistakes}).

If the empirical probability of $M_i$ is at most $\tau$,
we use $h_i$ to classify all remaining examples and terminate.
Otherwise, we find a region $G_i\subseteq S_i$ on which
$h_i$ contributes little to the total error.
To do so, we compute the span of the bottom $r$ eigenvectors
of the empirical second-moment matrix weighted by the indicator
of $M_i$ (Line~\ref{line:matrix}) and use this subspace to define
an ellipsoidal score (Line~\ref{line:score}).
We use $h_i$ to classify the points in $S_i$ with score
exceeding $K$ and continue on the remaining region
$S_{i+1}=S_i\setminus G_i$ (Line~\ref{line:regions}).
If the algorithm completes all $T$ rounds, it assigns
the label $1$ to the remaining points.

\begin{algorithm}[htbp]
\caption{\textsc{IterativeScoreBasedHinge}}
\label{alg main}
\begin{algorithmic}[1]
\State \textbf{Input:} Parameters $\eta,B,W$,
failure probability $\delta\in(0,1)$, and sample access
to a distribution $D$ that is $(\eta,B)$-regular with
respect to some unknown $\widetilde{\btheta}$
with $\|\widetilde{\btheta}\|_2\le W$.
\State \textbf{Output:} A hypothesis
$\widehat h:\{\pm1\}^d\to\{\pm1\}$.

\medskip

\State Let $R_0=W$ and $T=\ceil{\log_4(4BR_0)}$.
\label{line:param1}
\Comment{$R_0$: initial scale, $T$: maximum number of rounds}

\State Let $\tau=640\,\eta B^2$, $K=1/(160\,\eta B^2)$,
and $r$ be as in \Cref{def:regular}.
\label{line:param2} 
\Comment{$\tau$: stopping error threshold, $K$: score threshold, $r$: dimension of low-eigenvalue subspace}

\State Let $n$ be the sample size in \Cref{lm one step}
with failure probability $\delta/T$.
\State Let $S_0=\{\pm1\}^d$.
\For{$i=0,1,\dots,T-1$}
    \State Draw $n$ fresh examples from $D$ and let
    $\widehat D_i$ be their empirical distribution.

    \State Compute an $\eta$-approximate minimizer
    $\btheta^{*(i)}$ of $\mathcal{L}_{\widehat D_i,S_i}$
    and let $h_i=h_{\btheta^{*(i)}}$.
    \label{line:hinge}
    \Comment{Hinge loss minimization (\Cref{def:hinge})}

    \State Let $M_i=M_{\btheta^{*(i)},S_i}
    =\{(\x,y)\mid \x\in S_i,\,
    y\btheta^{*(i)}\cdot\bar\x\le 0\}$.
    \label{line:mistakes}

    \If{$\Pr_{(\x,y)\sim\widehat D_i}[M_i]\le\tau$}
        \State Return $\widehat h(\x)=h_j(\x)$ if
        $\x\in G_j$ for some $j<i$, and
        $\widehat h(\x)=h_i(\x)$ if $\x\in S_i$.
    \Else
        \State Let $\widehat{\bA}_i=
        \E_{(\x,y)\sim\widehat D_i}
        [\Ind\{M_i\}\bar\x\bar\x^\top]$
        and $V_i$ be the span of the bottom $r$
        eigenvectors of $\widehat{\bA}_i$.
        \label{line:matrix}

        \State Let $\ell_i(\x)=
        \ell_{\widehat{\bA}_i,V_i}(\x)$.
        \label{line:score}
        \Comment{Ellipsoidal score (\Cref{def score})}

        \State Let $G_i=S_i\cap\{\x\mid\ell_i(\x)>K\}$
        and $S_{i+1}=S_i\setminus G_i$.
        \label{line:regions}
    \EndIf
\EndFor
\State Return $\widehat h(\x)=h_j(\x)$ if
$\x\in G_j$ for some $j<T$, and
$\widehat h(\x)=1$ if $\x\in S_T$.
\end{algorithmic}
\end{algorithm}

\paragraph{Organization.}
In \Cref{sec hinge loss}, we establish structural properties
of approximate hinge-loss minimizers and introduce the invariant
maintained throughout the algorithm.
In \Cref{sec score and dimension reduction}, we define the
ellipsoidal score and analyze a single round of the algorithm.
Finally, in \Cref{sec:proof}, we combine the guarantees
across rounds to prove \Cref{th strong learner}.

\subsection{Hinge Loss Minimization and Progress Invariant}
\label{sec hinge loss}

In this subsection, we establish two properties of approximate
hinge-loss minimizers and introduce the invariant maintained
by \Cref{alg main} on the unclassified region.

We start by recalling some notation.
For $\btheta\in\R^{d+1}$, we write
$t_\btheta(\x)=\btheta\cdot\bar\x$ and
$h_\btheta(\x)=\sgn(t_\btheta(\x))$, where $\bar\x=(\x,1)$.
For a region $S\subseteq\{\pm1\}^d$, we denote 
$
    M_{\btheta,S}
    \eqdef \{(\x,y)\mid \x\in S,\ y t_\btheta(\x)\le 0\}.$
In particular, $M_{\btheta,S}$ contains every classification
error of $h_\btheta$ on $S$.
For a distribution $D$ over $\{\pm1\}^d\times\{\pm1\}$,
we write
$
    \bA_{\btheta,S}
    \eqdef \E_{(\x,y)\sim D}
    \left[
        \Ind\{(\x,y)\in M_{\btheta,S}\}\bar\x\bar\x^\top
    \right].$

\begin{definition}[Hinge Loss]\label{def:hinge}
Let $D$ be a distribution over
$\{\pm1\}^d\times\{\pm1\}$, and let
$S\subseteq\{\pm1\}^d$.
The (unnormalized) hinge loss on $S$ is
\[
    \mathcal{L}_{D,S}(\btheta)
    \eqdef
    \E_{(\x,y)\sim D}
    \left[
        \Ind\{\x\in S\}
        (1-y t_\btheta(\x))_+
    \right],
    \qquad \btheta\in\R^{d+1},
\]
where $(z)_+=\max\{z,0\}$.
For $\gamma\ge0$, a vector $\btheta^*\in\R^{d+1}$ is a
$\gamma$-approximate minimizer if
\[
    \mathcal{L}_{D,S}(\btheta^*)
    \le
    \inf_{\u\in\R^{d+1}}\mathcal{L}_{D,S}(\u)
    +\gamma.
\]
\end{definition}

We next establish two consequences of approximate hinge-loss
minimization that hold for arbitrary distributions over labeled
examples.

The first is a comparison between an approximate hinge-loss
minimizer $\btheta^*$ and an arbitrary vector $\btheta$.
The underlying optimality conditions are classical
(see, e.g., the linear programming formulation and its dual
in~\cite{BM92}).
We give a direct proof that allows for additive optimization
error in Appendix~\ref{app:hinge-comparison}.

\begin{lemma}[Hinge Loss Comparison]\label{lm hinge minimization}
Let $D$ be a distribution over
$\{\pm1\}^d\times\{\pm1\}$, 
$S\subseteq\{\pm1\}^d$, and $\gamma\ge0$.
Suppose that $\btheta^*$ is a $\gamma$-approximate minimizer
of $\mathcal{L}_{D,S}$.
Then, for every $\btheta\in\R^{d+1}$ and every $\lambda\ge0$,
$\E_{(\x,y)\sim D}
    \left[
        \Ind\{(\x,y)\in M_{\btheta^*,S}\}
        \min\{\abs{t_\btheta(\x)},\lambda\}
    \right]
    \le
    2\,\E_{(\x,y)\sim D}
    \left[
        \Ind\{(\x,y)\in M_{\btheta,S}\}
        \abs{t_\btheta(\x)}
    \right]
    +\gamma\lambda.$
\end{lemma}

Note that both sides of the inequality weight examples by
$\abs{t_\btheta(\x)}$, with the weight on the left-hand side
capped at $\lambda$.
Roughly speaking, if the weighted error of $h_\btheta$ on $S$
is small, then $h_{\btheta^*}$ makes few mistakes on points
in $S$ where $\abs{t_\btheta(\x)}$ is large.

To see why this holds, consider perturbing $\btheta^*$ to
$\btheta^*+s\btheta$ for some $s>0$.
On $M_{\btheta^*,S}\setminus M_{\btheta,S}$,
the original hinge loss is at least one and the signed margin
increases by $s\abs{t_\btheta(\x)}$.
Thus, the hinge loss decreases by at least
$\min\{s\abs{t_\btheta(\x)},1\}$.
On $M_{\btheta,S}$, the hinge loss increases by at most
$s\abs{t_\btheta(\x)}$, and on all remaining examples in $S$
it does not increase.
Since $\btheta^*$ is a $\gamma$-approximate minimizer,
the expected decrease cannot exceed the expected increase
by more than $\gamma$.
Taking $s=1/\lambda$ for $\lambda>0$ and multiplying by
$\lambda$ gives the desired bound on
$M_{\btheta^*,S}\setminus M_{\btheta,S}$.
The contribution of $M_{\btheta^*,S}\cap M_{\btheta,S}$
is bounded by the weighted error of $h_\btheta$,
which accounts for the factor of two.

An immediate consequence of \Cref{lm hinge minimization}
is a bound on the contribution of $M_{\btheta^*,S}$
to the second moment of $t_\btheta$.
Recall that this quantity is given by
\[
    \btheta^\top\bA_{\btheta^*,S}\btheta
    =
    \E_{(\x,y)\sim D}
    \left[
        \Ind\{(\x,y)\in M_{\btheta^*,S}\}
        t_\btheta(\x)^2
    \right].
\]

\begin{corollary}[Second-Moment Bound on the Mistake Set]
\label{lm low energy}
Let $D$ be a distribution over
$\{\pm1\}^d\times\{\pm1\}$, and let
$S\subseteq\{\pm1\}^d$.
Let $\btheta^*$ be a $\gamma$-approximate minimizer of
$\mathcal{L}_{D,S}$, where $\gamma\ge0$.
For every $\btheta\in\R^{d+1}$ and every $L>0$,
\[
    \btheta^\top \bA_{\btheta^*,S}\btheta
    \le
    L^2\left(
        2\Pr_{(\x,y)\sim D}[M_{\btheta,S}]+\gamma
    \right)
    +
    2\E_{(\x,y)\sim D}\left[
        \Ind\{\x\in S,\ \abs{t_\btheta(\x)}>L\}
        t_\btheta(\x)^2
    \right].
\]
\end{corollary}

The proof applies \Cref{lm hinge minimization} with
$\lambda=L$ and separately bounds the contribution of
points with $\abs{t_\btheta(\x)}>L$.
We defer the details to Appendix~\ref{app:low-energy}.

We will apply \Cref{lm low energy} with
$\btheta=\widetilde{\btheta}$, where $\widetilde{\btheta}$
is the vector witnessing the regularity of $D$.
By the first condition of \Cref{def:regular}, we have
$\Pr_{(\x,y)\sim D}[M_{\widetilde{\btheta},S}]\le\eta$
for every region $S$.
It therefore remains to control the contribution to the
second moment from points in $S$ where
$\abs{t_{\widetilde{\btheta}}(\x)}$ is large.

Recall from the overview that, in each round, we aim to
reduce the scale of $t_{\widetilde{\btheta}}$ on the
unclassified region.
For our purposes, it suffices that
$t_{\widetilde{\btheta}}$ can be uniformly approximated
on this region by an affine function whose coefficient
vector has small norm.
This motivates the following definition.

\begin{definition}[$R$-good region]\label{def good region}
Let $S\subseteq\{\pm1\}^d$, $\btheta\in\R^{d+1}$, and $R>0$.
We say that $S$ is \emph{$R$-good with respect to $\btheta$}
if there exists $\u\in\R^{d+1}$ such that
\[
    \norm{\u}_2\le R
    \qquad\text{and}\qquad
    \abs{t_\btheta(\x)-t_\u(\x)}\le R
    \quad\text{for every }\x\in S.
\]
Any such vector $\u$ is called a \emph{witness}.
\end{definition}

For example, if $\abs{t_\btheta(\x)}\le R$ for every
$\x\in S$, then $S$ is $R$-good with witness $\u=\mathbf{0}$.
Also, if $\norm{\btheta}_2\le R$, then every region $S$
is $R$-good with witness $\u=\btheta$.

More generally, if $S$ is $R$-good with respect to
$\widetilde{\btheta}$ with witness $\u$, then
\[
    \abs{t_{\widetilde{\btheta}}(\x)}
    \le \abs{t_\u(\x)}+R
    \qquad\text{for every }\x\in S.
\]
Since $\norm{\u}_2\le R$, the second condition of
\Cref{def:regular} allows us to control the tail of
$t_{\widetilde{\btheta}}$ on $S$ at scale $R$.
We formalize this observation in the following lemma.

\begin{lemma}[Tail Bounds on $R$-Good Regions]
\label{lm good region tail}
Let $D$ be a distribution over $\{\pm1\}^d\times\{\pm1\}$
that is $(\eta,B)$-regular with respect to
$\widetilde{\btheta}\in\R^{d+1}$.
Let $R>0$ and let $S\subseteq\{\pm1\}^d$ be $R$-good
with respect to $\widetilde{\btheta}$.
Define
$
    H_{S,\widetilde{\btheta}}(\x)
    \eqdef
    \Ind\{\x\in S\}
    \frac{\abs{t_{\widetilde{\btheta}}(\x)}}{R}.
$
Then
\[
    \Pr_{\x\sim D_\x}
    [H_{S,\widetilde{\btheta}}(\x)>B]\le\eta
    \qquad\text{and}\qquad
    \E_{\x\sim D_\x}
    \left[
        H_{S,\widetilde{\btheta}}(\x)^2
        \Ind\{H_{S,\widetilde{\btheta}}(\x)>B\}
    \right]
    \le\eta B^2.
\]
\end{lemma}

We defer the proof of \Cref{lm good region tail}
to \Cref{app good region tail}.

\smallskip

Suppose that $S$ is $R$-good with respect to
$\widetilde{\btheta}$ and let $\btheta^*$ be an
$\eta$-approximate minimizer of $\mathcal{L}_{D,S}$.
Applying \Cref{lm low energy} with
$\btheta=\widetilde{\btheta}$ and $L=BR$,
and using \Cref{lm good region tail}, we obtain
\[
    \widetilde{\btheta}^\top
    \bA_{\btheta^*,S}\widetilde{\btheta}
    \le B^2R^2(2\eta+\eta)+2\eta B^2R^2
    =5\eta B^2R^2.
\]
Thus, even if $h_{\btheta^*}$ makes many mistakes on $S$,
few of these mistakes occur on points where
$\abs{t_{\widetilde{\btheta}}(\x)}$ is large.
In particular, by Markov's inequality,
\begin{align}\label{eq known theta}
    \Pr_{(\x,y)\sim D}
    \left[
        (\x,y)\in M_{\btheta^*,S},\
        \abs{t_{\widetilde{\btheta}}(\x)}>R/4
    \right]
    \le
    \frac{16\widetilde{\btheta}^\top
    \bA_{\btheta^*,S}\widetilde{\btheta}}{R^2}
    \le O(\eta B^2).
\end{align}

So, if we could identify the region
\[
    G=\{\x\in S\mid
    \abs{t_{\widetilde{\btheta}}(\x)}>R/4\},
\]
we could use $h_{\btheta^*}$ to classify the points in $G$
at a cost of at most $O(\eta B^2)$ in total error.
Moreover, every point $\x\in S\setminus G$ satisfies
$\abs{t_{\widetilde{\btheta}}(\x)}\le R/4$.
Hence, the remaining region $S\setminus G$ is
$R/4$-good with respect to $\widetilde{\btheta}$,
with witness $\u=\mathbf{0}$.

Initially, $S_0=\{\pm1\}^d$ is $W$-good with respect to
$\widetilde{\btheta}$, with witness
$\u=\widetilde{\btheta}$, since
$\|\widetilde{\btheta}\|_2\le W$.
If we could repeat the above construction in each round,
the region $S_i$ of unclassified points would be
$R_i$-good with respect to $\widetilde{\btheta}$,
where $R_i=W/4^i$.
After $T=\ceil{\log_4(4BW)}$ rounds, we would have
$R_T\le 1/(4B)$.
By \Cref{lm good region tail},
\[
    \Pr_{\x\sim D_\x}
    \left[
        \x\in S_T,\
        \abs{t_{\widetilde{\btheta}}(\x)}>BR_T
    \right]
    \le\eta.
\]
Every other point $\x\in S_T$ satisfies
$\abs{t_{\widetilde{\btheta}}(\x)}\le BR_T<1$.
By the first condition of \Cref{def:regular},
such points have total probability mass at most $\eta$.
Thus, $\Pr_{\x\sim D_\x}[\x\in S_T]\le 2\eta$,
and we can assign an arbitrary label to the remaining points.
Since each round contributes at most $O(\eta B^2)$
to the total error, this would give a hypothesis with
error $O(\eta B^2\log(BW))$.

\subsection{Ellipsoidal Scores and Dimension Reduction}\label{sec score and dimension reduction}

The difficulty with the construction in \Cref{sec hinge loss}
is that we do not know the vector $\widetilde{\btheta}$ witnessing
the regularity of $D$.
Thus, we cannot directly identify the points $\x\in S$ for which
$\abs{t_{\widetilde{\btheta}}(\x)}>R/4$.
We first describe how to find a subset of $S$ on which we can
certify that $\abs{t_{\widetilde{\btheta}}(\x)}\le R/4$.

Recall that if $S$ is $R$-good with respect to $\widetilde{\btheta}$
and $\btheta^*$ is an $\eta$-approximate minimizer of
$\mathcal{L}_{D,S}$, then \Cref{lm low energy} and
\Cref{lm good region tail} imply that $\widetilde{\btheta}$
belongs to the set
\[
    \mathcal{E}=\{\bz\in\R^{d+1}\mid
    \bz^\top\bA_{\btheta^*,S}\bz\le C_1\eta B^2R^2\}
\]
for a sufficiently large universal constant $C_1$.
It therefore suffices to classify all points $\x\in S$ for which
$\sup_{\u\in\mathcal E}\abs{\u\cdot\bar\x}>R/4$.
Every remaining point satisfies
$\abs{t_{\widetilde{\btheta}}(\x)}\le R/4$.
When $\bA_{\btheta^*,S}$ is invertible, the remaining region is
the intersection of $S$ with an ellipsoidal sublevel set defined by
$\bA_{\btheta^*,S}^{-1}$.

The following definition also covers singular matrices and allows
us to restrict the directions $\u$ to a subspace $V$.

\begin{definition}[Ellipsoidal Scores]\label{def score}
Let $\bA\in\R^{(d+1)\times(d+1)}$ be a PSD matrix and let
$V\subseteq\R^{d+1}$ be a subspace.
The ellipsoidal score of $\x\in\R^d$ with respect to $\bA$ and $V$ is
\[
    \ell_{\bA,V}(\x)
    =\sup\{(\u\cdot\bar\x)^2\mid \u\in V,\ \u^\top\bA\u\le 1\}.
\]
When $V=\R^{d+1}$, we write $\ell_{\bA}(\x)$ for $\ell_{\bA,V}(\x)$.
\end{definition}

Let $\bP_V$ be the orthogonal projection onto $V$, and let
$\bC=\bP_V^\top\bA\bP_V$.
Then
\begin{equation}
    \ell_{\bA,V}(\x)=
    \begin{cases}
        \bar\x^\top\bC^\dagger\bar\x,
        & \text{if }\bP_V\bar\x\in\operatorname{Im}(\bC),\\
        +\infty,
        & \text{otherwise},
    \end{cases} \label{eq:closedform}
\end{equation}
where $\bC^\dagger$ denotes the Moore--Penrose pseudoinverse
of $\bC$.

The next lemma gives two properties of the ellipsoidal score
that we will use to analyze a round of \Cref{alg main}.
The first bounds $\abs{\bP_V\btheta\cdot\bar\x}$ on points
with low score. The second bounds the contribution to the total
error from predictions on points with high score.

\begin{lemma}[Mistakes Have Small Ellipsoidal Scores]\label{lm score}
    Let $D$ be a distribution over $\{\pm 1\}^d \times \{\pm 1\}$, $S \subseteq\{\pm 1\}^d$, and let $\btheta^* \in \R^{d+1}$. 
    Let $V \subseteq \R^{d+1}$ be an $r$-dimensional subspace. 
Write $\ell(\x)=\ell_{\bA_{\btheta^*,S},V}(\x)$.
Then the following hold.
    \begin{itemize}[leftmargin=*]
    \item For every $\btheta\in\R^{d+1}$ and every $\x\in\R^d$
with $\ell(\x)<\infty$,
$
    (\bP_V\btheta\cdot\bar\x)^2
    \le
    \ell(\x)\,
    (\bP_V\btheta)^\top
    \bA_{\btheta^*,S}
    (\bP_V\btheta).
$
        \item $\E_{(\x,y)\sim D}[\Ind\{M_{\btheta^*,S}\}\ell(\x)] \le r$ and for $K>0$, $\Pr_{(\x,y)\sim D}[\ell(\x)>K, (\x,y) \in M_{\btheta^*,S}] \le r/K$.
    \end{itemize}
\end{lemma}

\begin{proof}[Proof of \Cref{lm score}]
    We start with the first item.
    Let $s = (\bP_V\btheta)^\top \bA_{\btheta^*,S} (\bP_V\btheta)$. 
If $s=0$, every scalar multiple of $\bP_V\btheta$ is
feasible in the definition of $\ell(\x)$.
Since $\ell(\x)<\infty$, this implies
$\bP_V\btheta\cdot\bar\x=0$, which proves the first part
in this case. 
We may therefore assume that $s>0$.
Then we have $\bP_V \btheta /\sqrt{s} \in \left\{
    \u\in V:
    \u^\top\bA_{\btheta^*,S}\u\le1
\right\}$. By the definition of $\ell(\x)$,
$(\bP_V\btheta\cdot\bar\x)^2/s\le\ell(\x)$.
Multiplying by $s$ proves the first item.

    We next prove the second item.
    Let
\[
    \bC
    =\bP_V^\top\bA_{\btheta^*,S}\bP_V
    =\E_{(\x,y)\sim D}\left[
        \Ind\{M_{\btheta^*,S}\}
        (\bP_V\bar\x)(\bP_V\bar\x)^\top
    \right].
\]
The vectors $\bP_V\bar\x$ corresponding to examples
$(\x,y)\in M_{\btheta^*,S}$ of positive probability
span the image of $\bC$. Thus, for every such example,
we have $\ell(\x)=(\bP_V\bar\x)^\top\bC^\dagger(\bP_V\bar\x)$.
Therefore,
\begin{align*}
    \E_{(\x,y)\sim D}\left[
        \Ind\{M_{\btheta^*,S}\}\ell(\x)
    \right]
    &=
    \E_{(\x,y)\sim D}\left[
        \Ind\{M_{\btheta^*,S}\}
        \bar\x^\top\bC^\dagger\bar\x
    \right]\\
    &=
    \tr\left(
        \bC^\dagger
        \E_{(\x,y)\sim D}\left[
            \Ind\{M_{\btheta^*,S}\}
            (\bP_V\bar\x)(\bP_V\bar\x)^\top
        \right]
    \right)\\
    &=
    \tr(\bC^\dagger\bC)
    =
    \mathrm{rank}(\bC)
    \le r.
\end{align*}
Here, the second equality uses
$\bP_V\bC^\dagger\bP_V=\bC^\dagger$,
which follows from $\operatorname{Im}(\bC)\subseteq V$. 
Thus, by Markov's inequality, we have 
$\Pr_{(\x,y)\sim D}[\ell(\x)>K, (\x,y) \in M_{\btheta^*,S}] \le r/K$.
\end{proof}

We now apply \Cref{lm score} to the construction described above.
Let $S$ be an $R$-good region with respect to $\widetilde{\btheta}$
and let $\btheta^*$ be an $\eta$-approximate minimizer of
$\mathcal{L}_{D,S}$.
As in the overview, we first consider the full score
$\ell_{\bA_{\btheta^*,S}}$ and use $h_{\btheta^*}$ to classify
the points in $S$ whose score exceeds $K$.
Our choice of $K$ affects the progress we make on the
unclassified region and the error contributed by the classified region.

First, we want every point $\x$ that remains unclassified to satisfy
$\abs{t_{\widetilde{\btheta}}(\x)}\le R/4$.
By the first part of \Cref{lm score}, every such point satisfies
\[
    (\widetilde{\btheta}\cdot\bar\x)^2
    \le K\,\widetilde{\btheta}^\top
    \bA_{\btheta^*,S}\widetilde{\btheta}
    \le O(K\eta B^2R^2).
\]
Thus, it suffices to take $K\le c/(\eta B^2)$ for a sufficiently
small absolute constant $c>0$.

Second, we want to bound the error contributed by the points
we classify. For a score restricted to an $r$-dimensional
subspace $V$, the second part of \Cref{lm score} gives
\[
    \Pr_{(\x,y)\sim D}
    [\ell_{\bA_{\btheta^*,S},V}(\x)>K,\
    (\x,y)\in M_{\btheta^*,S}]
    \le r/K.
\]
Taking $K=c/(\eta B^2)$ gives an error bound of $O(r\eta B^2)$.
For the full score, $V=\R^{d+1}$ and $r=d+1$, so this bound
grows linearly with the dimension.

To remove the dependence on $d$, we take $r$ as in
\Cref{def:regular} and let $V$ be the span of the bottom
$r$ eigenvectors of $\bA_{\btheta^*,S}$.
Recall that
$\widetilde{\btheta}^\top\bA_{\btheta^*,S}\widetilde{\btheta}
\le O(\eta B^2R^2)$.
A lower bound on the eigenvalues of $\bA_{\btheta^*,S}$
on $V^\perp$ therefore gives an upper bound on the norm
of the component of $\widetilde{\btheta}$ outside $V$.

Let $\tau$ be the stopping threshold of \Cref{alg main}.
If $\Pr_{(\x,y)\sim D}[M_{\btheta^*,S}]>\tau$, then
\Cref{lm error to dimension} and the subspace anti-concentration
property of $D$ imply that at most $r-1$ eigenvalues of
$\bA_{\btheta^*,S}$ are smaller than $\tau/4$.
Since $r=O(B^2)$, the error bound per round is
$O(\eta B^4)$.
For the uniform distribution on the hypercube,
$B=O(\sqrt{\log(1/\eta)})$ by \Cref{lm uniform distribution},
so the subspace has dimension $O(\log(1/\eta))$ and the error
bound per round is $\widetilde{O}(\eta)$.

\begin{lemma}[Large Error Implies Few Small Eigenvalues]
\label{lm error to dimension}
Let $D$ be a distribution over $\{\pm1\}^d\times\{\pm1\}$,
let $S\subseteq\{\pm1\}^d$, and let $\btheta^*\in\R^{d+1}$.
Let $\lambda_1\le\cdots\le\lambda_{d+1}$ be the eigenvalues
of $\bA_{\btheta^*,S}$.
For $r\in[d+1]$, let $V$ be the $r$-dimensional subspace
spanned by the eigenvectors corresponding to
$\lambda_1,\ldots,\lambda_r$.
Suppose that for some $\tau\in(0,1)$,
\[
    \Pr_{(\x,y)\sim D}[M_{\btheta^*,S}]>\tau
    \qquad\text{and}\qquad
    \Pr_{\x\sim D_\x}[\norm{\bP_V\bar\x}_2^2\le r/2]
    \le\tau/2.
\]
Then $\lambda_k\ge\tau/4$ for every $k\in\{r,\ldots,d+1\}$.
\end{lemma}

Since $M_{\btheta^*,S}$ has probability greater than $\tau$
and $\norm{\bP_V\bar\x}_2^2\le r/2$ with probability at most
$\tau/2$, the examples in $M_{\btheta^*,S}$ satisfying
$\norm{\bP_V\bar\x}_2^2>r/2$ have total probability mass
at least $\tau/2$.
These examples contribute at least $r\tau/4$ to
$\tr(\bP_V\bA_{\btheta^*,S})=\sum_{i=1}^r\lambda_i$,
which implies $\lambda_r\ge\tau/4$.

\begin{proof}[Proof of \Cref{lm error to dimension}]
    Notice that
    \begin{align*}
        \E_{(\x,y)\sim D}[\Ind\{M_{\btheta^*,S}\}\norm{\bP_V\bar\x}_2^2] & = \E_{(\x,y)\sim D}[\Ind\{M_{\btheta^*,S}\} (\bP_V\bar \x)^\top (\bP_V\bar \x)] \\
        &= \E_{(\x,y)\sim D}[\Ind\{M_{\btheta^*,S}\} \tr(\bP_V \bar \x \bar \x^\top)] \\
        &= \tr(\bP_V \bA_{\btheta^*,S}).
    \end{align*}
    On the other hand, we have 
    \begin{align*}
        \E_{(\x,y)\sim D}\left[ \Ind\{M_{\btheta^*,S}\} \norm{\bP_V\bar\x}_2^2\right]
        &\ge \frac{r}{2}\Pr_{(\x,y)\sim D}\left[(\x,y)\in M_{\btheta^*,S},\norm{\bP_V\bar\x}_2^2>r/2\right]\\
        & \ge \frac{r}{2}\left(\Pr_{(\x,y)\sim D}[M_{\btheta^*,S}]- \Pr_{(\x,y)\sim D}[ \norm{\bP_V\bar\x}_2^2 \le r/2 ] \right)\\
        & \ge r\tau/4.
    \end{align*}
This implies that $r\lambda_r\ge\tr(\bP_V\bA_{\btheta^*,S}) =\sum_{i=1}^r\lambda_i\ge r\tau/4$.
Hence, $\lambda_r\ge\tau/4$, and therefore $\lambda_k\ge\lambda_r\ge\tau/4$ for every
$k\in\{r,\ldots,d+1\}$.
\end{proof}

We now analyze a single round of \Cref{alg main} under an
$(\eta,B)$-regular distribution.

\begin{lemma}[One-Step Progress]\label{lm one step}
Let $D$ be a distribution over $\{\pm1\}^d\times\{\pm1\}$
that is $(\eta,B)$-regular with respect to
$\widetilde{\btheta}\in\R^{d+1}$, where $\eta\in(0,1)$ and $B>4$.
Let $S\subseteq\{\pm1\}^d$ be $R$-good with respect to
$\widetilde{\btheta}$ for some $R>0$.
Let $\tau$, $r$, and $K$ be as in \Cref{alg main}.
For $\delta\in(0,1)$, let $\widehat D$ be the empirical
distribution of $n=\poly(d,1/\eta,\log(1/\delta))$
\iid examples drawn from $D$.

Let $\btheta^*$ be an $\eta$-approximate minimizer of
$\mathcal{L}_{\widehat D,S}$.
With probability at least $1-\delta$, the following hold.
\begin{enumerate}[leftmargin=*]
    \item If $\Pr_{(\x,y)\sim\widehat D}[M_{\btheta^*,S}]
    \le\tau$, then
    $
        \Pr_{(\x,y)\sim D}
        [\x\in S,\ h_{\btheta^*}(\x)\ne y]
        \le O(\eta B^2).
    $

    \item Suppose that
    $\Pr_{(\x,y)\sim\widehat D}[M_{\btheta^*,S}]>\tau$.
    Let $V$ be the span of the bottom $r$ eigenvectors of
    $\bA_{\btheta^*,S}$ computed under $\widehat D$, and let
    $\ell(\x)=\ell_{\bA_{\btheta^*,S},V}(\x)$.
    Then
    $
        \Pr_{(\x,y)\sim D}
        [\x\in S,\ \ell(\x)>K,\ h_{\btheta^*}(\x)\ne y]
        \le O(\eta B^4).
    $
    Moreover, the region
    $S'=S\cap\{\x\mid\ell(\x)\le K\}$
    is $R/4$-good with respect to $\widetilde{\btheta}$,
    with witness $\v=(\bI-\bP_V)\widetilde{\btheta}$.
\end{enumerate}
\end{lemma}

We briefly explain the proof of \Cref{lm one step}.
If the empirical probability of $M_{\btheta^*,S}$ is at most
$\tau$, using $h_{\btheta^*}$ on all of $S$ contributes
at most $O(\eta B^2)$ to the total error.
Otherwise, we use $h_{\btheta^*}$ only on the points in $S$
with score greater than $K$.
By \Cref{lm score}, the empirical error contributed by these
predictions is at most $r/K=O(\eta B^4)$.

To show that $S'$ is $R/4$-good, we bound the two components
of $\widetilde{\btheta}$ separately.
The lower bound on the eigenvalues of $\bA_{\btheta^*,S}$
on $V^\perp$ from \Cref{lm error to dimension}, together with
the upper bound on
$\widetilde{\btheta}^\top\bA_{\btheta^*,S}\widetilde{\btheta}$,
gives $\|(\bI-\bP_V)\widetilde{\btheta}\|_2\le R/4$.
For every $\x\in S'$, the bound $\ell(\x)\le K$ and
\Cref{lm score} give
$|\bP_V\widetilde{\btheta}\cdot\bar\x|\le R/4$.
Thus, $(\bI-\bP_V)\widetilde{\btheta}$ witnesses the
$R/4$-goodness of $S'$.

The detailed proof accounting for the empirical errors is given below.

\begin{proof}[Proof of \Cref{lm one step}]
Recall that
$H_{S,\widetilde{\btheta}}(\x)
=\Ind\{\x\in S\}\abs{t_{\widetilde{\btheta}}(\x)}/R$.
Throughout the proof, $\bA_{\btheta^*,S}$ is computed under
$\widehat D$, and $\tau=640\eta B^2$ and $K=1/(160\eta B^2)$
are as in \Cref{alg main}.
We first state the empirical estimates used in the proof.

\begin{claim}[Empirical Estimates]\label{cl: emprical}
For $n=\poly(d,1/\eta,\log(1/\delta))$, with probability at least $1-\delta$ the following hold:
\begin{enumerate}
    \item $\Pr_{(\x,y)\sim\widehat{D}}[M_{\widetilde{\btheta},S}]\leq 2\eta$;
    \item $\E_{(\x,y)\sim\widehat D}[H_{S,\widetilde{\btheta}}(\x)^2\Ind\{H_{S,\widetilde{\btheta}}(\x)>B\}]\leq 2\eta B^2$;
    \item $\Pr_{(\x,y)\sim \widehat D}[\|\bP_U \bar \x\|_2^2\leq r/2] \leq 2\eta B^2$ for every $r$-dimensional subspace $U$;
    \item The following bound holds for $G=\{\pm1\}^d$ and,
in the second case of the lemma, for $G=\{\x\mid\ell(\x)>K\}$.
\[
    \Pr_{(\x,y)\sim D}
    [(\x,y)\in M_{\btheta^*,S},\ \x\in G]
    \le
    \Pr_{(\x,y)\sim\widehat D}
    [(\x,y)\in M_{\btheta^*,S},\ \x\in G]
    +\eta B^2.
\]

\end{enumerate}
\end{claim}

We defer the proof of \Cref{cl: emprical}
to \Cref{app proof empirical}.
For the rest of the proof, assume that all four estimates hold.
We consider the two cases in the statement of the lemma.

In the first case,
$\Pr_{(\x,y)\sim\widehat D}[M_{\btheta^*,S}]\le\tau$.
By item~4 of \Cref{cl: emprical} with $G=\{\pm1\}^d$,
we have
\[
    \Pr_{(\x,y)\sim D}
    [\x\in S,\ h_{\btheta^*}(\x)\ne y]
    \le \Pr_{(\x,y)\sim D}[M_{\btheta^*,S}]
    \le\tau+\eta B^2=O(\eta B^2).
\]

In the second case,
$\Pr_{(\x,y)\sim\widehat D}[M_{\btheta^*,S}]>\tau$.
We apply \Cref{lm low energy} to the distribution $\widehat D$
with comparison vector $\widetilde{\btheta}/R$ and cutoff $B$.
Using items~1 and~2 of \Cref{cl: emprical}, we obtain
\begin{align*}
    \frac{\widetilde{\btheta}^\top \bA_{\btheta^*,S} \widetilde{\btheta}}{R^2} \le B^2(2\Pr_{(\x,y)\sim \widehat D}[M_{\widetilde{\btheta},S}]+\eta) + 2\E_{(\x,y)\sim \widehat D}[H_{S,\widetilde{\btheta}}(\x)^2\Ind\{H_{S,\widetilde{\btheta}}(\x)>B\}] \le 10\eta B^2.
\end{align*}
This gives $\widetilde{\btheta}^\top\bA_{\btheta^*,S}\widetilde{\btheta}\le 10\eta B^2R^2$.

Let $\v=(\bI-\bP_V)\widetilde{\btheta}$.
By item~3 of \Cref{cl: emprical},
$
    \Pr_{\x\sim\widehat D_\x}
    [\norm{\bP_V\bar\x}_2^2\le r/2]
    \le 2\eta B^2\le\tau/2.
$
Applying \Cref{lm error to dimension} to $\widehat D$
therefore shows that every eigenvalue of $\bA_{\btheta^*,S}$
on $V^\perp$ is at least $\tau/4$.
Since $\v\in V^\perp$ and $V$ is spanned by eigenvectors
of $\bA_{\btheta^*,S}$, we have
\[
    \frac{\tau}{4}\norm{\v}_2^2
    \le\v^\top\bA_{\btheta^*,S}\v
    \le\widetilde{\btheta}^\top
    \bA_{\btheta^*,S}\widetilde{\btheta}
    \le 10\eta B^2R^2,
\]
so $\norm{\v}_2^2\le 40\eta B^2R^2/\tau\le R^2/16$.

For every $\x\in S'$, we have $\ell(\x)\le K$ and
$\widetilde{\btheta}\cdot\bar\x-\v\cdot\bar\x
=\bP_V\widetilde{\btheta}\cdot\bar\x$.
Since
\[
    (\bP_V\widetilde{\btheta})^\top\bA_{\btheta^*,S}
    (\bP_V\widetilde{\btheta})
    \le\widetilde{\btheta}^\top
    \bA_{\btheta^*,S}\widetilde{\btheta},
\]
the first part of \Cref{lm score} gives
\[
    (\widetilde{\btheta}\cdot\bar\x-\v\cdot\bar\x)^2
    \le K\,(\bP_V\widetilde{\btheta})^\top
    \bA_{\btheta^*,S}(\bP_V\widetilde{\btheta})
    \le 10K\eta B^2R^2
    =\frac{R^2}{16}.
\]
This establishes that $S'$ is $R/4$-good with respect to
$\widetilde{\btheta}$, with witness $\v$.

Finally, by the second part of \Cref{lm score},
\[
    \Pr_{(\x,y)\sim\widehat D}
    [(\x,y)\in M_{\btheta^*,S},\ \ell(\x)>K]\le r/K.
\]
Thus, by item~4 of \Cref{cl: emprical},
\begin{align*}
    \Pr_{(\x,y)\sim D}
    [\x\in S,\ \ell(\x)>K,\ h_{\btheta^*}(\x)\ne y]
    &\le \Pr_{(\x,y)\sim D}
    [(\x,y)\in M_{\btheta^*,S},\ \ell(\x)>K]\\
    &\le r/K+\eta B^2\\
    &=O(r\eta B^2)=O(\eta B^4).
\end{align*}
\end{proof}

We now use \Cref{lm one step} to prove \Cref{th strong learner}.
In each round, \Cref{alg main} either uses the current halfspace
to classify all remaining points and terminates, or leaves an
$R_i/4$-good region for the next round.
Here $R_i=W/4^i$, and the initial region is $W$-good since
$\|\widetilde{\btheta}\|_2\le W$.
If the algorithm completes all $T$ rounds, the remaining
region is $R_T$-good with $R_T\le 1/(4B)$.
By \Cref{lm good region tail}, the points in this region with
$\abs{t_{\widetilde{\btheta}}(\x)}\ge 1$ have total probability
mass at most $\eta$.
By condition~(i) of \Cref{def:regular}, the same holds for
the points with $\abs{t_{\widetilde{\btheta}}(\x)}<1$.
Summing the error contributions over the $O(\log(BW))$ rounds
gives a total error of $O(\eta B^4\log(BW))$.
For the uniform distribution on the hypercube,
\Cref{lm uniform distribution} gives
$B=O(\sqrt{\log(1/\eta)})$ and
$W=\exp(O(\log^3(1/\eta)))$, yielding error
$\widetilde O(\eta)$.

\subsection{Proof of \Cref{th strong learner}}
\label{sec:proof}

Let $R_i=R_0/4^i$.
We claim that, with probability at least $1-\delta$, every
region $S_i$ constructed by \Cref{alg main} is $R_i$-good
with respect to $\widetilde{\btheta}$ and every round $i$
satisfies the conclusion of \Cref{lm one step} with
$S=S_i$ and $R=R_i$.

We prove the claim by induction.
Initially, $S_0=\{\pm1\}^d$ is $R_0$-good with respect to
$\widetilde{\btheta}$, with witness
$\bu^{(0)}=\widetilde{\btheta}$, since
$\|\widetilde{\btheta}\|_2\le W=R_0$.
Suppose that $S_i$ is $R_i$-good.
Conditioned on the preceding rounds,
$S_i$ is fixed and the examples drawn in round $i$ are
independent.
Thus, by \Cref{lm one step}, with probability at least
$1-\delta/T$, round $i$ satisfies the conclusion of the lemma.
If the algorithm does not terminate in round $i$, then
$\Pr_{(\x,y)\sim\widehat D_i}[M_{\btheta^{*(i)},S_i}]>\tau$.
By the second case of \Cref{lm one step}, $S_{i+1}$ is
$R_{i+1}$-good with witness
$\bu^{(i+1)}=(\bI-\bP_{V_i})\widetilde{\btheta}$.
A union bound over the at most $T$ rounds proves the claim.
For the remainder of the proof, we assume that this event holds.

By the second case of \Cref{lm one step}, for every round $j$
in which the algorithm does not terminate, we have
\begin{align*}
    \Pr_{(\x,y)\sim D}[\x\in G_j,\ \widehat h(\x)\neq y]
    &=
    \Pr_{(\x,y)\sim D}
    [\x\in S_j,\ \ell_j(\x)>K,\
    \sign(\btheta^{*(j)}\cdot\bar\x)\neq y]\\
    &\le O(\eta B^4).
\end{align*}
If the algorithm terminates in round $i$, then
$\Pr_{(\x,y)\sim\widehat D_i}[M_{\btheta^{*(i)},S_i}]
\le\tau$.
Thus, by the first case of \Cref{lm one step},
\[
    \Pr_{(\x,y)\sim D}
    [\x\in S_i,\ \widehat h(\x)\neq y]
    \le O(\eta B^2).
\]
Otherwise, $S_T$ is $R_T$-good with respect to
$\widetilde{\btheta}$, where $R_T=W/4^T\le 1/(4B)$.
By \Cref{lm good region tail},
\[
    \Pr_{\x\sim D_\x}
    [\x\in S_T,\ |\widetilde{\btheta}\cdot\bar\x|>BR_T]
    \le\eta.
\]
Every other point $\x\in S_T$ satisfies
$|\widetilde{\btheta}\cdot\bar\x|\le BR_T\le 1/4<1$.
By the first condition of \Cref{def:regular}, such points
have total probability mass at most $\eta$.
Hence, $\Pr_{\x\sim D_\x}[\x\in S_T]\le 2\eta$.

The regions $G_0,G_1,\ldots$ and the remaining region
of unclassified points form a partition of $\{\pm1\}^d$.
Summing their contributions to the total error, we obtain
\begin{align*}
    \err_D(\widehat h)
    &\le T\cdot O(\eta B^4)+O(\eta B^2)+2\eta\\
    &=O(T\eta B^4)
    =O(\eta B^4\log(BW)).
\end{align*}
It remains to bound the sample and computational complexity
of the algorithm.
Each round uses $n=\poly(d,1/\eta,\log(T/\delta))$ fresh
examples and runs in time $\poly(n,d,T)$.
Since the algorithm performs at most $T=O(\log(BW))$ rounds,
its total sample and computational complexity are
$\poly(d,1/\eta,\log(BW),\log(1/\delta))$.
\qed

\section{Outlier-Robust Algorithm: Proof of \Cref{thm:main-nasty}} \label{sec:outlier-robust} 

In this section, we prove \Cref{thm:main-nasty}, showing that our results extend to the Nasty Noise model.
This is done by first preprocessing the contaminated sample and filtering  out an $O(\eta)$ fraction of examples so that the uniform distribution on the retained dataset is regular. We then apply \Cref{th strong learner} to get a hypothesis with small error over the dataset. Uniform convergence guarantees that the hypothesis generalizes well to the target distribution $D$.

An $\eta$-corruption can change the empirical
probability of any event by at most $\eta$.
Consequently, the large-margin approximation and
subspace anti-concentration properties continue to
hold up to constant factors.
However, even a small fraction of outliers can
substantially increase the second moment in a given
direction. It therefore suffices to enforce
condition~(ii) of \Cref{def:regular}.

We make use of techniques from robust statistics \cite{diakonikolas2023algorithmic}, which, given an $\eta$-corrupted dataset of size $n$, run in polynomial time and preprocess it into a new dataset with  good tails by removing an $O(\eta)$-fraction of the examples. Specifically, we will make use of the following guarantee from \cite{diakonikolas2023algorithmic}.

\begin{fact}[Second Moment Filter, e.g.,  \cite{diakonikolas2023algorithmic}]\label{fact covfiltering}
Let $\eta\in (0,\eta_0)$ for a sufficiently small absolute constant $\eta_0$ and let $\delta \in (0,1)$.
There exists an algorithm that, given a set $Z$ of $n=\poly(d,1/\eta,\log(1/\delta))$  $\eta$-corrupted  samples from $U_d$ in $\poly(d,n)$ time with probability at least $1-\delta$, returns 
a subset $Z'$ of size $(1-O(\eta))n$ such that 
$\sup_{\|\v\|_2=1} \E_{\x\sim Z'}[(\v\cdot \x)^2]= 1+O(\eta\log(1/\eta))\;. $
\end{fact}

 \begin{proof}
Note that $U_d$ is subgaussian in every direction with constant subgaussian norm with mean zero and covariance $\bI_d$.
 Thus, by Proposition 2.3 of \cite{diakonikolas2023algorithmic}, a set of $n$ samples from $U_d$ is $(4\eta,O(\eta\sqrt{\log(1/\eta)}))$-stable with probability at least $1-\delta/2$.

 We run the randomized filter of Theorem 2.17 with the score of Proposition 2.19 from \cite{diakonikolas2023algorithmic}, and keep the final set $T$.
 The proof of the theorem gives that with  probability at least $2/3$ it holds that $|T|\geq (1-4\eta)n$ and $\|\E_{\x\sim T}[\x]\|_2=O(\eta\sqrt{\log(1/\eta)})$.
 The stopping condition of the algorithm of Theorem 2.17 is that the largest eigenvalue of the covariance of $T$ is at most $1+C \eta\log(1/\eta)$ for a sufficiently large constant $C>0$.
 The above mean and covariance bounds establish the second moment bound of the statement.
Conditioned on the stability of the clean sample, repeating the
filtering algorithm $O(\log(1/\delta))$ times and checking both
that $|T|\geq (1-O(\eta))n$ and that the second moment bound holds
using the eigenvalues of $\E_{\x\sim T}[\x\x^T]$ yields a success
probability of at least $1-\delta/2$.
 Finally, the union bound concludes the proof.
 \end{proof}

We show that after the preprocessing step using \Cref{fact covfiltering}, the 
uniform distribution over the resulting dataset $Z'$ is regular and thus by 
running \Cref{alg main} over it we get a hypothesis with $\widetilde{O}(\eta)$ 
error over the processed dataset. Since the dataset is obtained by only modifying 
an $O(\eta)$ fraction of the examples from the clean sample, uniform convergence 
ensures that the output hypothesis  also has $\widetilde{O}(\eta)$ error over $D$.

\begin{lemma}[Regularity after Filtering]\label{lm filter regular}
    Let $D$ be a distribution over $\{\pm1\}^d\times\{\pm1\}$ with $D_\x=U_d$ and $y=f(\x)$ for a halfspace $f$.
Let $\eta\in(0,\eta_0)$ for a sufficiently small absolute
constant $\eta_0>0$ and let $\delta\in(0,1)$.
Let $\widetilde{\btheta}\in\R^{d+1}$ be the vector given by \Cref{lm large margin approximation} for $f$ with $\eps=\eta$.
There is an algorithm that given $Z$, an $\eta$-corrupted sample of size $n=\poly(d,1/\eta,\log(1/\delta))$ from $D$, it runs in $\poly(n)$ time and returns $Z'\subseteq Z$ of size at least $(1-O(\eta))n$ such that with probability at least $1-\delta$, the uniform distribution over $Z'$ is $(O(\eta),B)$-regular with respect to $\widetilde{\btheta}$, where $B=O(\sqrt{\log(1/\eta)})$.
\end{lemma}

\begin{proof}[Proof of \Cref{lm filter regular}]
We show that running the filtering algorithm from \Cref{fact covfiltering} gives the dataset required in the statement.

    Let $Z^*$ be the set of $n$ clean samples, from which $Z$ is generated. We show that with high probability, the uniform distribution over $Z^*$ satisfies the following properties.
    \begin{enumerate}[label=(\alph*),leftmargin=*]
    \item $\Pr_{(\x,y)\sim Z^*}[y\widetilde{\btheta}\cdot\bar\x<1]\le 2\eta$.
    \item $\Pr_{(\x,y)\sim Z^*}[\norm{\bP_V\bar\x}_2^2\le r/2]\le 2\eta$ for every $r$-dimensional subspace $V\subseteq\R^{d+1}$ where $r=\min\{d+1,\lceil CB^2\rceil\}$ as in \Cref{def:regular}.
    \item $\E_{(\x,y)\sim Z^*}[g_\v(\x)]\ge\E_{\x\sim U_d}[g_\v(\x)]-\eta B^2$ for every unit vector $\v\in\R^d$, where $g_\v(\x)=(\v\cdot\x)^2\Ind\{\abs{\v\cdot\x}<b\}$, where $b\le B$.
\end{enumerate}
Note that for the distribution $D$ over $\R^{d}\times \{\pm 1\}$ with $D_\x=U_d$ and $y=f(\x)$, \Cref{lm large margin approximation} gives $\Pr_{(\x,y)\sim D}[y\widetilde{\btheta}\cdot\bar\x<1]\le\eta$. Thus, by the Hoeffding bound we obtain the first item.

For the second item, if $r=d+1$, the claim is immediate since
$\norm{\bP_V\bar\x}_2^2=d+1$ deterministically.
Otherwise, by \Cref{lm anti concentration}, the choice of $r$ gives
$\Pr_{\x\sim U_d}[\norm{\bP_V\bar\x}_2^2\le r/2]\le C'\exp(-cr)\le\eta$.
Since the sets $\{\x\mid\norm{\bP_V\bar\x}_2^2\le r/2\}$ form a class
of VC dimension $O(d^2)$, uniform convergence gives the second item.

For the third item, note that  $g_\v(\x)=\int_0^{b^2}\Ind\{t<(\v\cdot\x)^2<b^2\}\,dt$. 
Moreover, each set $\{\x\mid t<(\v\cdot\x)^2<b^2\}$ is a union of two intersections of two halfspaces in $\R^d$, so these sets form a class of VC dimension $O(d)$. By uniform convergence, their empirical and true probabilities differ by at most $\eta$ simultaneously for all $\v$ and $t$, and integrating over $t\in[0,b^2]$ gives the third item, since $b\le B$. 

For the rest of the proof, we assume the three properties hold for $Z^*$, and the filtering algorithm succeeds. We show that the resulting filtered dataset $Z'$ satisfies the three regularity conditions.

For the first regularity condition, since $Z'$ and $Z^*$ only differ by $O(\eta n)$ examples, and $\Pr_{(\x,y)\sim Z^*}[y\widetilde{\btheta}\cdot\bar\x<1]\le 2\eta$, we know that $\Pr_{(\x,y)\sim Z'}[y\widetilde{\btheta}\cdot\bar\x<1] \le O(\eta)$. Similarly, for the third regularity condition, since 
$\Pr_{(\x,y)\sim Z^*}[\norm{\bP_V\bar\x}_2^2\le r/2]\le 2\eta$, we have that 
 $\Pr_{(\x,y)\sim Z'}[\norm{\bP_V\bar\x}_2^2\le r/2]\le O(\eta) \le O(\eta B^2)$.

It remains to show that the uniform distribution over $Z'$ satisfies the second regularity condition. Let $b = B/2$. 
Fix a unit vector $\v\in\R^d$. We show that $\E_{\x\sim Z'}[(\v\cdot\x)^2\Ind\{\abs{\v\cdot\x}\ge b\}]$ is small.
We have
\begin{align*}
\E_{\x\sim Z'}[(\v\cdot\x)^2\Ind\{\abs{\v\cdot\x}\ge b\}]=\E_{\x\sim Z'}[(\v\cdot\x)^2]-\E_{\x\sim Z'}[g_\v(\x)].
\end{align*}
By \Cref{fact covfiltering}, $\E_{\x\sim Z'}[(\v\cdot\x)^2]$ is at most $1+O(\eta\log(1/\eta))$. We analyze the second term.
Let $J$ be the indexed multiset of uncorrupted examples
retained in $Z'$.
Since $g_\v(\x) \in [0,b^2]$,
we have 
\begin{align*}
\E_{\x\sim Z'}[g_\v(\x)]\ge\frac{1}{n}\sum_{\x \in J}g_\v(\x)\ge\E_{\x\sim Z^*}[g_\v(\x)]-O(\eta b^2)
\ge\E_{\x\sim U_d}[g_\v(\x)]-O(\eta B^2).
\end{align*}
By Hoeffding's inequality, for $s>0$, $\Pr_{\x\sim U_d}[\abs{\v\cdot\x}\ge s]\le 2\exp(-s^2/2)$, so
\begin{align*}
\E_{\x\sim U_d}[(\v\cdot\x)^2\Ind\{\abs{\v\cdot\x}\ge b\}]&=b^2\Pr_{\x \sim U_d}[\abs{\v\cdot\x}\ge b]+\int_b^\infty 2s\Pr_{\x\sim U_d}[\abs{\v\cdot\x}\ge s]\,ds \le\eta B^2\;.
\end{align*}
Since $\E_{\x \sim U_d}[(\v\cdot\x)^2]=1$, this gives $\E_{\x\sim U_d}[g_\v(\x)]\ge 1-\eta B^2$. Combining the above, we get
\begin{align*}
\E_{\x\sim Z'}[(\v\cdot\x)^2\Ind\{\abs{\v\cdot\x}\ge B/2\}]= O(\eta B^2).
\end{align*}
Combining the above bounds, we conclude that the uniform distribution over $Z'$ is $(O(\eta),B)$-regular with respect to $\widetilde{\btheta}$, concluding the proof.
\end{proof}

\begin{proof}[Proof of \Cref{thm:main-nasty}]
It suffices to consider $\eta$ smaller than an absolute constant since otherwise $O(\eta\log(1/\eta))$ is larger than $1$ for a sufficiently large implicit constant.

    We run \Cref{alg main} over the filtered sample $Z'$ obtained by \Cref{lm filter regular} with probability of failure $\delta/3$. Conditioned on this event, by \Cref{th strong learner}, we know that with probability at least $1-\delta/3$, the output hypothesis $\widehat{h}$ satisfies $\err_{Z'}(\widehat h) \le O(\eta \log^5(1/\eta)).$ Let $Z^*$ be the set of clean samples, from which the corrupted sample is generated.
    Since the output hypothesis of \Cref{alg main} is a decision list of $T=O(\log^3(1/\eta))$ halfspaces over regions defined by a sequence of ellipsoids, the VC dimension of the class of possible output hypotheses is $O(Td^2\log T)$. By uniform convergence, with probability at least $1-\delta/3$, the error over $Z^*$ of any hypothesis from the class is $\eta$-close to that over $D$. Since $Z'$ and $Z^*$ only differ in $O(\eta)$-fraction of the examples, by the union bound, we know that the output hypothesis satisfies $\err_D(\widehat h) \le O(\eta \log^5(1/\eta))$.
\end{proof}

\section{Conclusions} \label{sec:cons}

In this work, we studied the problem of agnostically learning
halfspaces under the uniform distribution on the Boolean
hypercube. We gave a fully polynomial-time algorithm achieving
error $\widetilde{O}(\opt)+\eps$, substantially improving the
dependence on $\opt$ of previous algorithms. Our approach also
extends to the nasty noise model, where it achieves error
$O(\eta\log^5(1/\eta))$ under an $\eta$-fraction of adversarial
sample corruption.

Halfspaces are a basic example of multi-index models, which
are functions that depend on a small number of linear projections
of the input. Substantial algorithmic progress on learning
multi-index models has been made in recent years, primarily
under structured continuous distributions, including Gaussian
and logconcave marginals~\cite{DiakonikolasIKZ25,DiakonikolasIKR25,DamianLB25,diakonikolas2026robust,DIKM26}.
We view our result as a step toward a broader understanding
of how to exploit this structure for efficient robust learning
under discrete distributions. It would be interesting to obtain
comparable robustness and efficiency guarantees for broader
classes of multi-index models under the uniform distribution
on the hypercube and other discrete distributions.

\section*{Acknowledgements}
We thank Daniel Kane for useful discussions in the early stages of this project.

\section*{AI Statement}
The authors developed the approach of combining hinge loss
minimization, the large-margin approximation implicit
in~\cite{DeDFS14}, and a spectral analysis of the second-moment
matrix of the mistakes. These ingredients suffice to obtain
our quasipolynomial-time proper learning algorithm.
The idea of iteratively using ellipsoids to identify regions
on which to predict, which leads to our polynomial-time
algorithm, arose in the course of discussions
between the authors and GPT-6.
The authors also generalized this algorithm from the uniform
distribution on the hypercube to the broader class of regular
distributions (\Cref{def:regular}).

The manuscript was written by the authors. In preparing
the final version, OpenAI GPT models were used to audit
the proofs, identify typographical errors, and make minor
improvements to the presentation.
They were also used to prepare \Cref{fig:score-regions}.

\newpage

\bibliography{mydb}
\bibliographystyle{halpha-abbrv}

\appendix
\crefalias{section}{appendix}
\crefalias{subsection}{appendix}
\crefalias{subsubsection}{appendix}

\newpage

\section*{Appendix}

\section{Omitted Technical Facts} \label{ssec:app-technical}
In this section, we state standard technical facts that will be useful in our proofs.

\begin{fact}[Hoeffding's inequality on the hypercube (Theorem~2.2.2 in \cite{Ver18})]
    \label{fact:hoeffding}
    Let $x \sim U_d$ and let $v \in \R^d$ be a nonzero
    vector. For every $t > 0$, we have
    \[
        \Pr_{x \sim U_d}[v \cdot x \ge t]
        \le \exp\left(-\frac{t^2}{2\|v\|_2^2}\right), \quad \Pr_{x \sim U_d}[|v \cdot x| \ge t]
        \le 2\exp\left(-\frac{t^2}{2\|v\|_2^2}\right).
    \]
\end{fact}

\begin{fact}[Hanson--Wright inequality on the hypercube (Theorem~6.2.1 in \cite{Ver18})]\label{hanson-wright}
Let $\x \sim U_d$ and let $\bP \in \R^{d \times d}$ be symmetric.
There is an absolute constant $c_1>0$ such that, for every $t>0$,
\[
    \Pr_{\x \sim U_d}\left[
        \abs{\x^\top \bP \x - \E_{\x \sim U_d}[\x^\top \bP \x]} \ge t
    \right]
    \le 2 \exp\left(-c_1 \min\left(
        \frac{t^2}{\norm{\bP}_{\mathrm{F}}^2},
        \frac{t}{\norm{\bP}_\op}
    \right)\right).
\]
\end{fact}

\section{Omitted Details in \Cref{sec:alg}}\label{app alg}

\subsection{Regularity under the Uniform Distribution on the Hypercube}\label{app uniform}

In this section, we present omitted details for analysis of uniform distribution over the hypercube and show that the input distribution is regular. In \Cref{app large margin approximation}, we give the proof of \Cref{lm large margin approximation}. In \Cref{app anti concentration}, we show \Cref{lm anti concentration}. In \Cref{app uniform distribution}, we present the proof of \Cref{lm uniform distribution}.

\subsubsection{Proof of \Cref{lm large margin approximation}}\label{app large margin approximation}
For a function $g:\{\pm1\}^d\to\R$, define its Chow vector by
$\bchi(g)=\E_{\x\sim U_d}[g(\x)\bar\x]$. 
We use the following two results from \cite{DeDFS14}.

\begin{fact}[Theorem~7 in \cite{DeDFS14}]\label{fact chow distance to error}
Let $f:\{\pm 1\}^d \to \{\pm 1\}$ be a halfspace and let $g: \{\pm 1\}^d \to [-1,1]$ be a bounded function. Let $\beta \in (0,1)$. Suppose that $\norm{\bchi(f)-\bchi(g)}_{2} \le \beta$, then $\E_{\x\sim U_d}[\abs{f(\x)-g(\x)}]\le 2^{-\Omega(\log^{1/3}(1/\beta))}$.
\end{fact}

\begin{fact}[Implication of Theorem~10 and its proof in \cite{DeDFS14}]\label{fact small chow parameter}
    Let $f:\{\pm 1\}^d \to \{\pm 1\}$ be a halfspace. For every $\beta \in (0,1)$, there exists a vector $\v \in \R^{d+1}$ with $\norm{\v}_2 \le O(1/\beta^2)$ such that the function $g(\x) = P_1(\v\cdot\bar\x)$ satisfies $\norm{\bchi(f)-\bchi(g)}_2 \le \beta$. Here, for $s \in \R$, we denote by $P_1(s) = \sign(s)$ if $\abs{s} \ge 1$ and $s$ otherwise.
\end{fact}

\begin{proof}[Proof of \Cref{lm large margin approximation}]
Let
\[
    \beta=\exp\!\left(-C_1\log^3(1/\eps)\right),
\]
where $C_1>0$ is a sufficiently large universal constant.
By \Cref{fact small chow parameter}, there exists
$\v\in\R^{d+1}$ with $\norm{\v}_2=O(\beta^{-2})$ such that
$g(\x)=P_1(\v\cdot\bar\x)$ satisfies
$\norm{\bchi(f)-\bchi(g)}_2\le\beta$.
By \Cref{fact chow distance to error} and the choice of $C_1$,
\[
    \E_{\x\sim U_d}\!\left[\abs{f(\x)-g(\x)}\right]
    \le \eps/2.
\]

Set $\widetilde{\btheta}=2\v$. Taking the universal constant $C_0$ in the
statement sufficiently large gives
\[
    \|\widetilde{\btheta}\|_2
    =2\norm{\v}_2
    \le O(\beta^{-2})
    \le W(\eps).
\]
If $f(\x)t_{\widetilde{\btheta}}(\x)<1$, then
$f(\x)(\v\cdot\bar\x)<1/2$, and hence
$f(\x)g(\x)<1/2$.
Since $f(\x)\in\{\pm1\}$ and $g(\x)\in[-1,1]$, we have
$\abs{f(\x)-g(\x)}=1-f(\x)g(\x)$. Therefore,
\[
\begin{aligned}
    \Pr_{\x\sim U_d}
    \left[f(\x)t_{\widetilde{\btheta}}(\x)<1\right]
    &\le
    \Pr_{\x\sim U_d}
    \left[\abs{f(\x)-g(\x)}>1/2\right] \\
    &\le
    2\E_{\x\sim U_d}
    \left[\abs{f(\x)-g(\x)}\right]
    \le \eps \;.
\end{aligned}
\]
\end{proof}

\subsubsection{Proof of \Cref{lm anti concentration}}\label{app anti concentration}

    We write the projection matrix $\bP_V$ as follows
    \begin{align*}
        \bP_V =
        \begin{pmatrix}
            \bP & \bp \\
            \bp^\top & t_0
        \end{pmatrix},
    \end{align*}
    where $\bP \in \R^{d \times d}$ indexes the first $d$ hypercube
    coordinates and $t_0 \in \R$ corresponds to the artificial coordinate.
    Since $\E_{\x \sim U_d}[\x\x^\top] = \bI_d$, we know that
    \begin{align*}
        \E_{\x \sim U_d}[\norm{\bP_V \bar\x}_2^2]
        &= \E_{\x \sim U_d}[\x^\top \bP \x + 2 \bp\cdot \x + t_0] \\
        &= \tr(\bP) + t_0 = \tr(\bP_V) = r.
    \end{align*}
    Suppose that $\norm{\bP_V \bar\x}_2^2 \le r/2$, then it must be
    the case that
    $\x^\top \bP \x - \E_{\x \sim U_d}[\x^\top \bP \x] \le -r/4$
    or $2\bp\cdot\x \le -r/4$. We show that both events have small
    probability under $U_d$.

    Since $\norm{\bP}_\op \le \norm{\bP_V}_\op \le 1$ and
    $\norm{\bP}_{\mathrm{F}}^2 \le \norm{\bP_V}_{\mathrm{F}}^2 \le r$,
    by Hanson–Wright inequality (\Cref{hanson-wright}) and Hoeffding's
    inequality, we have
    \begin{align*}
        \Pr_{\x \sim U_d}\left[
            \abs{\x^\top \bP \x - \E_{\x \sim U_d}[\x^\top \bP \x]}
            \ge r/4
        \right]
        &\le 2 \exp\left(-c_1 \min\left(
            \frac{(r/4)^2}{\norm{\bP}_{\mathrm{F}}^2},
            \frac{r/4}{\norm{\bP}_\op}
        \right)\right)
        \le 2 \exp(-c_1 r/16), \\
        \Pr_{\x \sim U_d}[2\bp\cdot \x \le -r/4]
        &\le \exp\left(-\frac{(r/8)^2}{2\norm{\bp}_2^2}\right)
        \le \exp(-r/128).
    \end{align*}
    A union bound completes the proof.

\subsubsection{Proof of \Cref{lm uniform distribution}}\label{app uniform distribution}

Let a halfspace $f\in \H$ that has $\pr_{(\x,y)\sim D}[f(\x)\neq y]\leq \eta$.
By \Cref{lm large margin approximation} there exists $\widetilde{\btheta}\in \R^{d+1}$ with $\|\widetilde{\btheta}\|_2\le\exp(O(\log^3(1/\eta)))$ such that $\Pr_{\x\sim U_d}[f(\x)t_{\widetilde{\btheta}}(\x)<1]\le\eta$.
Now, for the event $y t_{\widetilde{\btheta}}(\x)<1$ to be satisfied it has to be that  either  $y\neq f(\x)$ or $f(\x)t_{\widetilde{\btheta}}(\x)<1$.
Therefore, by the union bound it holds that $\Pr_{(\x,y)\sim D}[yt_{\widetilde{\btheta}}(\x)<1]\le2\eta$. This proves the first property of \Cref{def:regular}.

Now choose $B=C\sqrt{\log(1/\eta)}$ for a sufficiently large constant $C>0$.
Fix a unit direction $\v\in \R^d$. By Hoeffding's inequality, for $s>0$, we have 
\begin{align*}
    \Pr_{\x\sim U_d}[\abs{\v\cdot\x}>s] \le 2 \exp(-s^2/2).
\end{align*}
Thus, we have 
\begin{align*}
\E_{\x\sim U_d}[(\v\cdot\x)^2\Ind\{\abs{\v\cdot\x}\ge B/2\}]&=(B/2)^2\Pr_{\x \sim U_d}[\abs{\v\cdot\x}\ge B/2]+\int_{B/2}^\infty 2s\Pr_{\x\sim U_d}[\abs{\v\cdot\x}\ge s]\,ds \le\eta B^2/4,
\end{align*}
which proves the second property of \Cref{def:regular}.

Finally, let $r=\min\{d+1,\lceil CB^2\rceil\}$ be as in \Cref{def:regular}.
If $r=d+1$, the third condition is immediate since
$\norm{\bP_V\bar\x}_2^2=d+1$.
Otherwise, by \Cref{lm anti concentration}, for every
$r$-dimensional subspace $V$ of $\R^{d+1}$, we have
$\Pr_{\x\sim U_d}[\norm{\bP_V\bar\x}_2^2\le r/2]
\le C'e^{-cr}\le 2\eta B^2$.
This gives us the third condition.
This concludes the proof that $D$ is $(2\eta,B)$-regular with respect to $\widetilde{\btheta}$.

\subsection{Omitted Details in \Cref{sec hinge loss}}

In this section, we give omitted details in \Cref{sec hinge loss}. In \Cref{app:hinge-comparison}, we prove \Cref{lm hinge minimization} and in \Cref{app:low-energy}, we give the proof of \Cref{lm low energy}.

\subsubsection{Proof of \Cref{lm hinge minimization}} \label{app:hinge-comparison}
The case $\lambda=0$ is immediate.
Fix $\lambda>0$ and set $s=1/\lambda$.
All expectations in the proof are over $(\x,y)\sim D$.
We compare $\btheta^*$ with $\btheta^*+s\btheta$.

On $M_{\btheta^*,S}\setminus M_{\btheta,S}$, we have
$y t_{\btheta^*}(\x)\le0$ and $y t_\btheta(\x)>0$.
The initial pointwise hinge loss is therefore at least $1$,
and the perturbation increases the signed affine value by
$s\abs{t_\btheta(\x)}$.
Consequently, the pointwise hinge loss decreases by at least
$\min\{s\abs{t_\btheta(\x)},1\}$.

On $M_{\btheta,S}$, the pointwise hinge loss increases by at
most $s\abs{t_\btheta(\x)}$, since the hinge loss is
$1$-Lipschitz.
On all remaining labeled examples with $\x\in S$, we have
$y t_\btheta(\x)>0$, so the perturbation does not increase
the hinge loss.
Taking expectations and using approximate optimality gives
\[
\begin{aligned}
    -\gamma
    &\le
    \mathcal{L}_{D,S}(\btheta^*+s\btheta)
    -\mathcal{L}_{D,S}(\btheta^*)\\
    &\le
    -\E\left[
        \Ind\{(\x,y)\in
            M_{\btheta^*,S}\setminus M_{\btheta,S}\}
        \min\{s\abs{t_\btheta(\x)},1\}
    \right]\\
    &\qquad+
    s\,\E\left[
        \Ind\{(\x,y)\in M_{\btheta,S}\}
        \abs{t_\btheta(\x)}
    \right].
\end{aligned}
\]
Multiplying by $\lambda$ and rearranging, we obtain
\[
\begin{aligned}
    &\E\left[
        \Ind\{(\x,y)\in
            M_{\btheta^*,S}\setminus M_{\btheta,S}\}
        \min\{\abs{t_\btheta(\x)},\lambda\}
    \right]\\
    &\qquad\le
    \E\left[
        \Ind\{(\x,y)\in M_{\btheta,S}\}
        \abs{t_\btheta(\x)}
    \right]
    +\gamma\lambda.
\end{aligned}
\]
Finally,
\[
\begin{aligned}
    &\E\left[
        \Ind\{(\x,y)\in
            M_{\btheta^*,S}\cap M_{\btheta,S}\}
        \min\{\abs{t_\btheta(\x)},\lambda\}
    \right]\\
    &\qquad\le
    \E\left[
        \Ind\{(\x,y)\in M_{\btheta,S}\}
        \abs{t_\btheta(\x)}
    \right].
\end{aligned}
\]
Adding the last two inequalities proves the lemma. 

\subsubsection{Proof of \Cref{lm low energy}} \label{app:low-energy}
We have
\begin{align*}
    \btheta^\top \bA_{\btheta^*,S}\btheta
    &=
    \E_{(\x,y)\sim D}\left[
        \Ind\{M_{\btheta^*,S}\}t_\btheta(\x)^2
    \right]\\
    &\le
    \tau\,\E_{(\x,y)\sim D}\left[
        \Ind\{M_{\btheta^*,S}\}
        \min(\abs{t_\btheta(\x)},\tau)
    \right]\\
    &\quad+
    \E_{(\x,y)\sim D}\left[
        \Ind\{M_{\btheta^*,S},\
            \abs{t_\btheta(\x)}>\tau\}
        t_\btheta(\x)^2
    \right]\\
    &\le
    \tau\left(
        2\E_{(\x,y)\sim D}\left[
            \Ind\{M_{\btheta,S}\}
            \abs{t_\btheta(\x)}
        \right]
        +\gamma\tau
    \right)\\
    &\quad+
    \E_{(\x,y)\sim D}\left[
        \Ind\{M_{\btheta^*,S},\
            \abs{t_\btheta(\x)}>\tau\}
        t_\btheta(\x)^2
    \right]\\
    &\le
    \tau^2\left(
        2\Pr_{(\x,y)\sim D}[M_{\btheta,S}]+\gamma
    \right)\\
    &\quad+
    2\E_{(\x,y)\sim D}\left[
        \Ind\{\x\in S,\ \abs{t_\btheta(\x)}>\tau\}
        t_\btheta(\x)^2
    \right].
\end{align*}
Here, the second inequality follows from
\Cref{lm hinge minimization} with $\lambda=\tau$.
The last inequality uses
$2\tau z\le 2\tau^2+\Ind\{z>\tau\}z^2$ for $z\ge0$,
and the fact that both mistake sets are restricted to $S$.

\subsubsection{Proof of \Cref{lm good region tail}}\label{app good region tail}

Let $\u$ be the witness of $S$. We write $\u = (\Tilde{\u},u_0)$, where $\Tilde{\u} \in \R^d$ and $u_0 \in \R$. Since $\norm{\Tilde{\u}}_2 \le R$ and $\abs{u_0} \le R$, for every $\x \in S$, we have
    \begin{align*}
        |t_{\widetilde{\btheta}}(\x)| \le \abs{t_\u(\x)} + R  \le \abs{\Tilde{\u}\cdot\x} +2R.
    \end{align*}
Notice that if $\Tilde{\u} = \vec 0$, then for every $\x \in \{\pm 1\}^d$, $H_{S,\widetilde{\btheta}}(\x) \le 2$ and 
\Cref{lm good region tail} holds automatically. Otherwise, if we denote by $\w$ the unit vector parallel to $\Tilde{\u}$, then for every $\x \in \{\pm 1\}^d$, we have $H_{S,\widetilde{\btheta}}(\x) \le 2 + \abs{\w\cdot\x}.$ 

Consider a fixed $\x$ such that $H_{S,\widetilde{\btheta}}(\x)>B$, then $\abs{\w\cdot\x} \ge H_{S,\widetilde{\btheta}}(\x) - 2 > B/2$. This further implies that $H_{S,\widetilde{\btheta}}(\x) \le 2\abs{\w\cdot\x}$. Given this we get
\begin{align*}
   & H^2_{S,\widetilde{\btheta}}(\x) \Ind\{H_{S,\widetilde{\btheta}}(\x)>B\} \le 4(\w\cdot\x)^2\Ind\{\abs{\w\cdot\x}> B/2\} \\
   & \Ind\{H_{S,\widetilde{\btheta}}(\x)>B\} \le \Ind\{\abs{\w\cdot\x} > B/2\} \le \frac{4(\w\cdot\x)^2}{B^2}\Ind\{\abs{\w\cdot\x} > B/2\}.
\end{align*}
Since $D$ is $(\eta,B)$-regular with respect to $\widetilde{\btheta}$, by taking the expectation above, we get
\begin{align*}
        \Pr_{\x \sim D_\x}[H_{S,\widetilde{\btheta}}(\x)>B] \le \eta, \qquad \E_{\x\sim D_\x}[H^2_{S,\widetilde{\btheta}}(\x) \Ind\{H_{S,\widetilde{\btheta}}(\x)>B\}] \le \eta B^2.
    \end{align*}

\subsection{Proof of \Cref{cl: emprical}}\label{app proof empirical}

Since $S$ and $\widetilde{\btheta}$ do not depend on $\widehat D$, and by the first regularity condition, $\Pr_{(\x,y)\sim D}[M_{\widetilde{\btheta},S}]\le\eta$, A Chernoff bound gives the first item.

For the second item, let $Z(\x)=H_{S,\widetilde{\btheta}}(\x)^2\Ind\{H_{S,\widetilde{\btheta}}(\x)>B\}$, which also does not depend on $\widehat D$. By the second regularity condition, $\E_{\x\sim D_\x}[Z(\x)]\le\eta B^2$. Moreover, since $S$ is $R$-good witnessed by some $\u$ with $\norm{\u}_2\le R$, every $\x\in S$ satisfies $|\widetilde{\btheta}\cdot\bar\x|\le R+\abs{\u\cdot\bar\x}\le R(1+\sqrt{d+1})$, so $0\le Z(\x)\le 4(d+1)$. 
By Bernstein's inequality, we know that with high probability $\E_{\x\sim\widehat D_\x}[Z(\x)]\le 2\eta B^2$.

Furthermore, the sets $\{(\x,y)\mid \x\in S,\ y\ba\cdot\bar\x\le 0\}$, $\{\x\mid\bar\x^\top\bGamma\bar\x>K'\}$ and $\{\x\mid\norm{\bP_U\bar\x}_2^2\le r/2\}$, for $\ba\in\R^{d+1}$, PSD $\bGamma$, $K'\ge 0$ and subspaces $U$, are halfspaces in the features $y\bar\x$ and $\bar\x\bar\x^\top$ (intersected with the fixed set $S$). Hence the events obtained by intersecting and taking unions of at most three such sets form a class of VC dimension $O(d^2)$, and by uniform convergence, for $n=\poly(d,1/\eta,\log(1/\delta))$, their empirical and true probabilities differ by at most $\eta B^2$ with probability at least $1-\delta/2$.
By the third regularity condition, $\Pr_{\x \sim D_{\x}}[\norm{\bP_U\bar\x}_2^2\le r/2]\le\eta B^2$ for every $r$-dimensional $U$, so $\Pr_{\x\sim\widehat D_\x}[\norm{\bP_U\bar\x}_2^2\le r/2]\le 2\eta B^2$, which is the third item.

Finally, by the closed form expression of $\ell$ in \ref{eq:closedform}, we have that we can express the event $\ell(\x)>K$ as the union of two quadratic threshold events. For a PSD matrix $\bA$ and a
subspace $V$, let $\bC=\bP_V\bA\bP_V$ and
$\mathbf{Q}=\bP_V-\bC\bC^\dagger$.  Then,  since $\mathbf{Q}$ is the orthogonal projection onto
$V\cap\ker(\bC)$, we have that \[
\{\x:\ell_{\bA,V}(\x)>K\}
=
\{\x:\bar\x^\top\mathbf{Q}\bar\x>0\}
\cup
\{\x:\bar\x^\top\bC^\dagger\bar\x>K\},
\]
where the first event accounts for points with infinite
score. Thus, the uniform convergence bound above gives
the fourth item.  A union bound completes the proof of \Cref{cl: emprical}.

\end{document}